\documentclass[journal]{IEEEtran}
\usepackage{array}
\usepackage{lineno}
\usepackage{graphicx}
\usepackage{epstopdf}
\usepackage{xcolor}
\usepackage{amssymb,amsfonts,amsmath,amscd,mathrsfs,bm}
\usepackage{fancyhdr}
\usepackage{marvosym}
\usepackage{amsthm}
\usepackage{booktabs}
\usepackage{longtable}
\usepackage{multirow}
\usepackage{makecell}
\usepackage{hhline}
\usepackage{stmaryrd}
\usepackage{dcolumn}
\usepackage{algorithm}
\usepackage{algorithmic}
\usepackage{lipsum}
\usepackage[mathscr]{eucal}
\usepackage{txfonts}
\usepackage{mathtools}
\usepackage{cite}
\usepackage{subfigure}
\usepackage{tikz}
\usepackage{multicol}
\usepackage{balance}
\usepackage{float}
\usepackage{hyperref}
\usepackage{gensymb}
\usepackage{verbatim}
\usepackage{setspace}
\usepackage{ulem}
\usepackage{blindtext}
\usepackage{diagbox}
\usepackage{afterpage}
\usepackage{placeins}
\usepackage{siunitx}
\usepackage{graphicx}
\usepackage{multirow}
\usepackage{siunitx}
\usepackage{caption}
\makeatletter

\newcommand{\Rmnum}[1]{\expandafter\@slowromancap\romannumeral #1@}
\makeatother

\newcommand{\tabincell}[2]{\begin{tabular}{@{}#1@{}}#2\end{tabular}}

\begin{document}
\title{Physics-Guided Moment Estimation Adaptive Weighting Learning for
Heterogeneous Field Reconstruction}


\author{Aina~Wang,
        Guanjie~You,
        Tongbo~Li,
        Chen~Wang,
        Pan~Qin
\thanks{
This work was supported in part by the
Joint Program of the Science and Technology Plan
of Liaoning Province (Natural Science Foundation--Doctoral
Research Initiation Project) under Grant 2025-BSLH-159,
and in part by the Basic Scientific Research Project
of the Education Department of Liaoning Province
(Innovation Team Program--Young Talent)
under Grant LJ222610124001.}
\thanks{Aina Wang and Guanjie You are with College of Information, Liaoning University, Shenyang, 110036 China
(e-mail: wangaina@lnu.edu.cn; 20241409116@smail.lnu.edu.cn).}
\thanks{Tongbo Li is with School of Artificial Intelligence, Shenyang University of Technology, Shenyang 110870, China (e-mail: tbli6403@ceec.net.cn).}
\thanks{Chen Wang and Pan Qin are with the School of Control Science and Engineering, Dalian University of Technology, Dalian 116024, China (e-mail: chenwang@dlut.edu.cn; qp112cn@dlut.edu.cn).}
}

\markboth{IEEE Transactions on Knowledge and Data Engineering}%
{Shell \MakeLowercase{\textit{et al.}}: Bare Demo of IEEEtran.cls for IEEE Journals}

\maketitle

\begin{abstract}
Systems of partial differential equations with industrial  processes 
involving multiple coupled  variables in heterogeneous media. 
However, prevalent physics-informed neural networks (PINNs) often underperform in these scenarios. 
Discrepancies in physical attributes and severe magnitude mismatch among loss terms are inherent to heterogeneous media, 
which prevent traditional PINNs from balancing global optimization with local loss convergence. 
To this end, a physics-guided moment-estimation adaptive-weighting learning (PGME-AWL) framework is proposed for physical-field reconstruction in heterogeneous media. Its MEAW mechanism exploits the first- and second-order moments of cross-loss relative optimization deviations to mitigate severe, time-varying loss magnitude imbalances. A decoupling-coupling training strategy is further developed to coordinate global optimization and individual objective refinement by separately optimizing and subsequently integrating loss objectives through adaptive weighting. Moreover, conditional convergence results are established under smoothness, gradient compatibility, and gradient dominance assumptions.
Finally, extensive experiments, including comparisons with state-of-the-art methods and detailed ablation studies, validate the effectiveness and feasibility of PGME-AWL. 
 On the heterogeneous Maxwell benchmark, PGME-AWL reduces the relative $L_2$ error $E_z$ by 96.40\% and increases the $R^2$ of $H_x$ by 17.91\% compared with the Leaky Integral Controller method.
\end{abstract}

\begin{IEEEkeywords}
Adaptive weighting,
heterogeneous media,
moment estimation,
physical field reconstruction,
physics-informed neural networks 
\end{IEEEkeywords}

\IEEEpeerreviewmaketitle

\section{Introduction}
\IEEEPARstart{P}{hysical} field reconstruction is essential for monitoring\cite{chen2022intelligent} and controlling complex industrial processes\cite{jiang2025physics}. 
Such processes are commonly governed by systems of partial differential equations (PDEs) involving multiple spatially and temporally coupled variables\cite{11456773}. 
In practical scenarios, however, physical parameters are often spatially discontinuous or highly heterogeneous due to material interfaces\cite{leveque1994immersed}, multiphase structures\cite{hashin1963variational}, or varying medium properties\cite{kanit2003determination}. 

Physics-based and data-driven methods have both made substantial contributions to physical field reconstruction. 
Physics-based methods explicitly model governing laws\cite{karniadakis2021physics}, thereby offering physically interpretability.
However, their performance may be limited by simplifying assumptions\cite{duraisamy2019turbulence}, 
uncertain parameters\cite{moens2005survey}, 
and high computational costs\cite{mani2023perspective}. 
While, data-driven methods can capture complex nonlinear relationships in observational data, such as deep learning methods with its well-known approximation ability \cite{wu2025data,lecun2015deep,schmidhuber2015deep,bengio2013representation}.
Nevertheless, they often require large amounts of training data. Moreover, methods that rely solely on data and neglect physical knowledge may produce physically inconsistent predictions, particularly the scene with respect to sparse observations.

\begin{figure}[h!]
    \centering
 \includegraphics[width=1\linewidth]{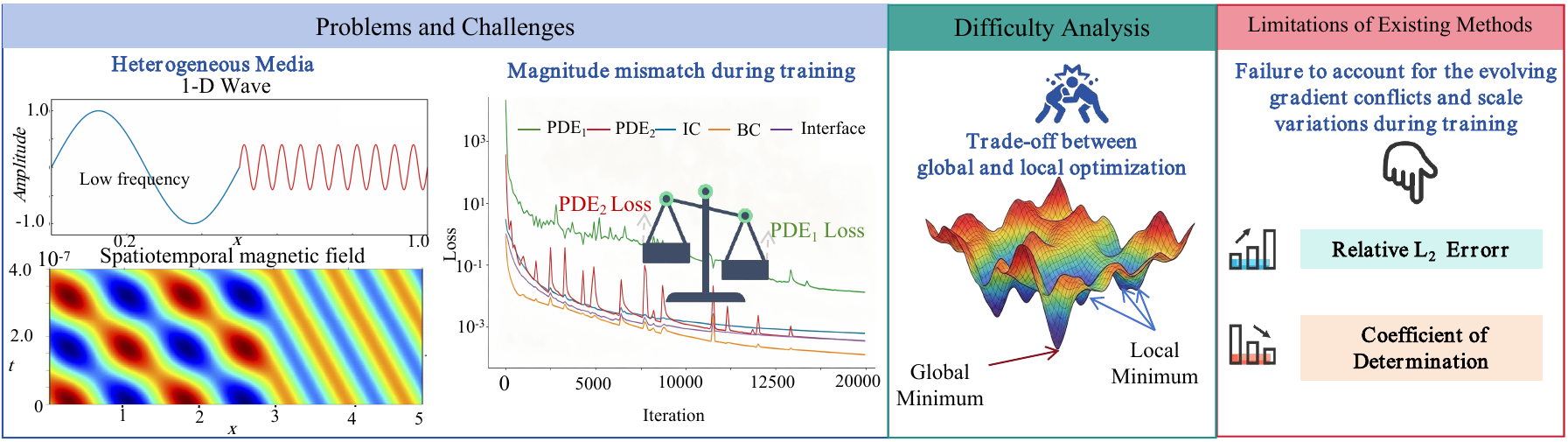}
    \caption{Challenges and limitations of existing PINN-based methods}
    \label{fig1-260821}
\end{figure}

Physics-informed neural networks (PINNs)\cite{raissi2019physics} provide a promising direction by incorporating governing equations and available observations.
This enables physical fields to be reconstructed with limited labeled data while preserving physical consistency\cite{cuomo2022scientific,11195715}.
 Representative examples include recovering velocity and pressure fields from flow visualizations via hidden fluid mechanics \cite{raissi2020hidden}, 
reconstructing dense velocity and pressure fields from sparse PIV/PTV measurements using the incompressible Navier-Stokes (N-S)  equations \cite{wang2022dense, drazin2006navier}, 
and inferring three-dimensional velocity and pressure fields from tomographic background-oriented Schlieren images \cite{cai2021flow}.
However, 
such physical constraints are typically incorporated as multiple loss terms, 
transforming PINN training into an inherently composite optimization problem.
Notably, the composite nature of PINN training becomes exacerbated by spatial variations in physical properties across subdomains. 
    The resulting discrepancies in loss magnitudes and convergence rates render fix-weighting schemes ineffective\cite{yu2022gradient,zhang2022analyses,jagtap2022physics}.
Here, dominant loss terms may overshadow smaller yet critical components during gradient updates.
Consequently, dynamic weighting strategy assigned to each loss component are essential.
These challenges are illustrated in Fig. \ref{fig1-260821}.

 Existing methods have made considerable efforts for this area.
 \cite{mcclenny2023self} proposed
self-adaptive PINNs that employ trainable pointwise
weights and a min--max optimization strategy
to emphasize challenging training regions. 
 However, these pointwise weights may grow unbounded
as the unmasked losses increase, 
necessitating  designed masking functions and additional safeguards against numerical overflow.
\cite{song2024loss} proposed LA-PINN,
which employs an auxiliary attention network for
each loss term to adaptively assign pointwise weights
through adversarial training.
However, the need for multiple auxiliary networks
increases architectural and optimization complexity
as the number of loss terms grows.
 \cite{barreau2025control} formulated PINN training as a stochastic control problem and proposed integral and Leaky Integral Controller (LIC) to adapt the physics-loss weight, with the latter improving robustness to model mismatch. 
 However, LIC  improves cross-loss coordination through feedback-based adaptation of the physics-loss weight, the conflicts among loss-specific gradients remains.
\cite{liu2025config} proposed ConFIG,
which resolves gradient conflicts by constructing
conflict-free update directions and balancing
projected gradient magnitudes.
However, computing loss-specific gradients
introduces additional training overhead,
while dynamic scale imbalances among
loss objectives remain insufficiently addressed.
Existing methods primarily address loss-scale imbalance or gradient conflicts, without fully characterizing the evolving relative optimization dynamics across heterogeneous objectives.

To address the imbalance in loss magnitudes and optimization dynamics, this paper proposes a physics-guided moment-estimation adaptive-weighting learning (PGME-AWL) method for heterogeneous field reconstruction. Specifically, we develop a moment-estimation adaptive-weighting (MEAW) mechanism that characterizes cross-loss relative optimization deviations. 
The first- and second-order moments regulate the direction and scale of adaptive weight adjustments, respectively, enabling history-aware and scale-adaptive coordination among heterogeneous loss components.
The resulting adaptive weights are incorporated into the training objective to dynamically balance individual loss components. Furthermore, conditional convergence results are established under specified assumptions to characterize the optimization behavior of PGME-AWL. Finally, extensive experiments on representative heterogeneous PDE systems, including comparisons with state-of-the-art (SOTA) methods and ablation studies, demonstrate the effectiveness of the proposed framework.

The main contributions of this work are as follows:
\begin{enumerate}
    \item We propose a PGME-AWL to effectively address the severe, time-varying loss magnitude mismatch for heterogeneous field reconstruction.
    \item  We develop a decoupling–coupling training strategy that independently characterizes the  individual loss objectives and subsequently couples them through adaptive weighting to coordinate global optimization and individual objective refinement.
    \item We establish conditional convergence results under smoothness, gradient compatibility, and gradient dominance assumptions, providing theoretical insights into the optimization behavior of PGME-AWL.
\end{enumerate}

The rest of this article is organized as follows. Section~\ref{sec:260825-01} briefly reviews the fundamentals of PINNs. 
Section~\ref{sec:260825-02} presents the proposed PGME-AWL framework, 
detailing the generalized formulation for industrial systems in heterogeneous media, 
the data-physics-hybrid method framework, the decoupling-coupling training strategy, and its theoretical justification. Section~\ref{sec:260825-03} conducts extensive experiments to evaluate the accuracy and efficiency of PGME-AWL, incorporating comparisons with  SOTA  baselines, comprehensive ablation studies, and some discussions. Finally, Section~\ref{sec:260825-04} concludes this article.\section{Preliminaries}\label{sec:260825-01}
{\subsection{Brief Overview of PINN} 
Consider a general parameterized nonlinear PDE given by:
\begin{equation}\label{eq:260825-01}
\boldsymbol{u}_t(\boldsymbol{x}, t) + \mathcal{N}[\boldsymbol{u}(\boldsymbol{x}, t); \boldsymbol{\lambda}] = \boldsymbol{g}(\boldsymbol{x}, t), \  \boldsymbol{x} \in \Omega \subseteq \mathbb{R}^d, \  t \in [0, T],
\end{equation}
where $\boldsymbol{x}$ and $t$ denote the spatial and temporal variables, respectively, and $\mathcal{N}[\cdot; \boldsymbol{\lambda}]$ represents a system of differential operators parameterized by physical attributes $\boldsymbol{\lambda}$ defined over $\Omega$. Let $\Omega$ be a bounded spatial domain with a smooth boundary $\partial\Omega$, and $[0, T]$ be the  time interval. The spatiotemporal computational domain is defined as $\mathbb{D} = \bar{\Omega} \times [0, T] \subset \mathbb{R}^{d+1}$, where $\bar{\Omega} = \Omega \cup \partial\Omega$ denotes the closure of $\Omega$. The vector-valued functions $\boldsymbol{u}, \boldsymbol{g}: \mathbb{D} \rightarrow \mathbb{R}^{d_u}$ represent the unknown physical field and the corresponding source term, respectively. Let $X$ and $Y$ denote the appropriate Banach spaces (e.g., Hilbert or Sobolev space) defined over $\mathbb{D}$ for $\boldsymbol{u} \in X$ and $\boldsymbol{g} \in Y$ satisfying \eqref{eq:260825-01}.\if false
Consequently, \eqref{eq:260825-01} can be used to model general physical processes across  engineering scopes with a homogeneous domain. For example,  
in incompressible fluid flow\cite{drazin2006navier}, let $\boldsymbol{u} = [\boldsymbol{v}^\top, p]^\top \in \mathbb{R}^{d+1}$ be defined as the combined state of the velocity field $\boldsymbol{v} \in \mathbb{R}^d$ and pressure $p \in \mathbb{R}$. Defining the differential operator as $\mathcal{N}[\boldsymbol{u}; \boldsymbol{\lambda}] = (\boldsymbol{v} \cdot \nabla)\boldsymbol{v} + \frac{1}{\rho}\nabla p - \nu \nabla^2 \boldsymbol{v}$ parameterized by $\boldsymbol{\lambda} = [\rho, \nu]^\top$, \eqref{eq:260825-01} directly simplifies to the N-S equations governing momentum conservation, where $\rho$ and $\nu$ denote the fluid density and kinematic viscosity of the uniform medium, respectively.

 Specifically, when the physical attributes $\boldsymbol{\lambda}$ are known over $\Omega$, \eqref{eq:260825-01} constitutes a forward problem in a homogeneous medium. 
The corresponding inverse problem with unknown $\boldsymbol{\lambda}$ can be solved by using  observational data, enabling simultaneous physical field reconstruction and parameter identification.
Thus, we focus on the forward problem to elaborate on the formulation of standard PINNs, in which the unknown physical field $\boldsymbol{u}(\boldsymbol{x}, t)$ is approximated by a neural network $\hat{\boldsymbol{u}}(\boldsymbol{x}, t; \boldsymbol{\Theta})$ parameterized by a set of trainable parameters.\fi
The parameterized residual function with respect to \eqref{eq:260825-01} can be given by the following
\begin{equation}\label{eq:260825-02}\notag
\boldsymbol{\hat f}(\boldsymbol{x}, t;\boldsymbol{\Theta}; \boldsymbol{\lambda})= \hat{\boldsymbol{u}}_t(\boldsymbol{x}, t; \boldsymbol{\Theta}) + \mathcal{N}[\hat{\boldsymbol{u}}(\boldsymbol{x}, t; \boldsymbol{\Theta}); \boldsymbol{\lambda}] - \boldsymbol{g}(\boldsymbol{x}, t).
\end{equation}
Consequently, the total loss function to train PINNs is formulated as $\displaystyle
\text{MSE} = \text{MSE}_D + \text{MSE}_P,
$
where $\text{MSE}_D$  and
$\text{MSE}_P$ are the data-driven loss and physics-informed loss, respectively.
  \if false $\displaystyle \text{MSE}_D=\frac{1}{\text{card}\left(D\right)}\sum_{\left(\boldsymbol{x}, t, \boldsymbol{u}\right) \in D}\left\Vert\hat{\boldsymbol{u}}\left(\boldsymbol{x}, t ; \boldsymbol{\Theta}_{U}\right)-\boldsymbol{u}(\boldsymbol{x}, t)\right\Vert_{2}^2,
$
where $D$ denotes the dataset sampled from the above-mentioned sparse observational data, and $\text{card}(D)$ represents the cardinality of $D$. 
Here, $\text{card}(\cdot)$ is consistently used to denote the cardinality of a given set in this paper.
$\displaystyle
\text{MSE}_P=\frac{1}{\text{card}\left(E\right)}\sum_{\left(\boldsymbol{x}, t\right) \in E}\left\Vert\boldsymbol{\hat f}(\boldsymbol{x}, t;\boldsymbol{\Theta};\boldsymbol{\lambda})\right\Vert_{2}^2$,
where $E$ denote the set of collocation points randomly sampled from $\Omega$.\fi
Readers can be
referred to \cite{raissi2019physics} for the details.

 Note that PDE in \eqref{eq:260825-01} is well-posed, guaranteeing the existence and uniqueness of the solution $\boldsymbol{u}\in X$. 
 Under suitable assumptions on the neural
approximation and training procedure,
as discussed in our previous work
\cite{aina2025physically},
the sequence of approximate solutions 
$
\displaystyle \left\{\hat{\boldsymbol u}(\boldsymbol{x},t;\boldsymbol{\Theta}^{(j)})\right\}_{j=1}^{\infty}
$
satisfies
$
\displaystyle \lim_{j\to\infty}
\left\|
\hat{\boldsymbol u}(\cdot,\cdot;\boldsymbol{\Theta}^{(j)})
-\boldsymbol u
\right\|_{X}
=0.
$
Accordingly, 
for any $\varepsilon>0$  there exists $J_{\varepsilon}\in\mathbb{N}$, such that  for all $ j\geq J_{\varepsilon}$, achieving
$\left\|
\hat{\boldsymbol{u}}
(\cdot,\cdot;\boldsymbol{ \Theta}^{(j)})
-
\boldsymbol{u}(\boldsymbol{x},t)
\right\|_{X}
<\varepsilon.
$
However, 
considering practical scenarios, a severe magnitude imbalance between the loss components $\text{MSE}_D$ and $\text{MSE}_P$ commonly arises. 
Meanwhile, 
tuning fixed loss weights via trial-and-error is infeasible, 
as loss magnitudes fluctuate dynamically throughout training. Furthermore, 
manually setting additional weight hyper-parameters is redundant and inconvenient for users. 
This issue is particularly pronounced in heterogeneous media, where physical attributes vary abruptly in space. 
Consequently, 
a method  addressing these limitations to heterogeneous field  reconstruction is proposed in the following sections.
{\section{Methods}\label{sec:260825-02}
In this section, we first formulate the governing equations for physical-field reconstruction in heterogeneous media. We then introduce the proposed PGME-AWL framework, including the MEAW mechanism for dynamically coordinating heterogeneous loss objectives and the decoupling-coupling training strategy for reconciling global optimization with individual objective refinement. 
Finally, we establish conditional convergence results for PGME-AWL under specified assumptions.
\subsection{Problem Formulation}
Building upon the general PDE formulation \eqref{eq:260825-01} for homogeneous medium in Section~\ref{sec:260825-01}, we consider a spatiotemporal physical field governed by heterogeneous physical attributes. Let the spatial domain $\Omega \subseteq \mathbb{R}^{d}$ consist of $Q$ non-overlapping subdomains,
$
\displaystyle \Omega = \bigcup_{q=1}^{Q}\Omega_q,
\ 
\Omega_{i} \cap \Omega_{j} = \emptyset,\  i\neq j \in \mathcal{Q},
$
where each subdomain $\Omega_q$ is characterized by a distinct set of physical attributes $\boldsymbol{\lambda}_q$, $\mathcal{Q}=\left\{1,2,\cdots,Q\right\}$ is the set of non-overlapping subdomains. 
Accordingly, the heterogeneous field dynamics within each subdomain are governed by
\begin{equation}\label{eq:260902-01}
\boldsymbol{u}_{qt}(\boldsymbol{x},t)
\hspace{-0.5mm}+\hspace{-0.5mm}
\mathcal{N}_{q}
[\boldsymbol{u}_{q}(\boldsymbol{x},t);\boldsymbol{\lambda}_q]
\hspace{-1mm}=
\boldsymbol{g}_q(\boldsymbol{x},t),
\quad
\hspace{-2mm}(\boldsymbol{x},t)\in\Omega_q\times[0,T].
\end{equation}
Here,  $\boldsymbol{u}_q$ and $\boldsymbol{g}_q$ denote the physical field and source term in $\Omega_q$, respectively, and $\mathcal{N}_q[\cdot;\boldsymbol{\lambda}_q]$ denotes the corresponding differential operator parameterized by $\boldsymbol{\lambda}_q$. 
Defining the spatiotemporal subdomain  $\mathbb D_q
=
\Omega_q\times(0,T)$
. 
For each $q\in\mathcal Q$, we define the solution space
$ \displaystyle 
X_q=H^{r_q}(\mathbb D_q;\mathbb R^{d_u,q})
$. 
Here, $H^{r_q}$ denotes a Sobolev Hilbert space, where $r_q$
is chosen to ensure that the governing operators and the required interface traces are well-defined; $d_{u,q}$ denote the numbers of components
of the state variable $\boldsymbol u_q$ in region $q$.
\newtheorem{remark}{\bf Remark}
\begin{remark}\label{rem:260920-01}
The heterogeneous field is represented in the product space
$\displaystyle
\mathcal X=\prod_{q=1}^{Q}X_q,
$
$\boldsymbol u=(\boldsymbol u_1,\boldsymbol u_2, \cdots,\boldsymbol u_Q)
\in\mathcal X,
$
equipped with the norm
$\displaystyle
\|\boldsymbol u\|_{\mathcal X}^{2}
=
\sum_{q=1}^{Q}\|\boldsymbol u_q\|_{X_q}^{2}.
$
Since $Q$ is finite and each $X_q$ is Hilbert,
$\mathcal X$ is also a Hilbert space.
\end{remark}
The PDE residual associated with \eqref{eq:260902-01} is defined as
\begin{equation}\label{eq:260902-02}
\begin{aligned}
\boldsymbol{\hat f}_{P, q}&\left(\boldsymbol{x},t;\boldsymbol{\Theta};\boldsymbol{\lambda}_q \right) :=\\
&\boldsymbol{\hat u}_{qt}(\boldsymbol{x},t;\boldsymbol{\Theta}_q) + \mathcal{N}_{q}\left[\boldsymbol{\hat u}_{q}(\boldsymbol{x},t;\boldsymbol{\Theta}_q);\boldsymbol{\lambda}_q\right] - \boldsymbol{g}_q(\boldsymbol{x},t).
\end{aligned}
\end{equation}
\if false
Consequently, the corresponding physics-based residual loss term $\mathcal{L}_{P,q}$ over subdomain $\Omega_q$ is discretized via Monte Carlo sampling as
\begin{equation}\label{eq:260902-03}
\mathcal{L}_{P,q}(\boldsymbol{\Theta}; \mathcal{N}_q, \boldsymbol{\lambda}_q, \boldsymbol{g}_q) = \frac{1}{N_{P,q}} \sum_{m=1}^{N_{P,q}} \left\| \mathcal{R}_{P,q}\left(\boldsymbol{x}_{q}^{(m)}, t_{q}^{(m)}; \boldsymbol{\Theta}\right) \right\|_2^2,
\end{equation}
where $\left\{\left(\boldsymbol{x}_{q}^{(m)}, t_{q}^{(m)}\right)\right\}_{m=1}^{N_{P,q}} \subset \Omega_q \times [0, T]$ represents the set of $N_{P,q}$ residual collocation points sampled in subdomain $\Omega_q$, and $\|\cdot\|_2$ denotes the standard Euclidean $L_2$ norm.
\fi
Here, $\boldsymbol{\hat u}_q(\boldsymbol{x},t;\boldsymbol{\Theta}_q)$
denotes the neural approximation of the physical field
in $\Omega_q$, parameterized by $\boldsymbol{\Theta}_q$.
Considering the practical heterogeneous situation over $\Omega$, the physical attributes vary across subdomains, i.e., $\boldsymbol{\lambda}_i\neq\boldsymbol{\lambda}_j$ for at least one pair $i\neq j$.
Furthermore,  for two adjacent heterogeneous subdomains $\Omega_i$ and $\Omega_j$ are connected through interfaces, which denoted by
$\Gamma_{qj}=\partial\Omega_q\cap\partial\Omega_j.$
Note that the heterogeneous physical fields are interaction at their interfaces, which can be expressed in a general operator form as
\begin{equation}\label{eq:260825-07}
\mathcal{B}_{q}
[\boldsymbol{u}_q;\boldsymbol{\lambda}_q]
=
\mathcal{B}_{j}
[\boldsymbol{u}_j;\boldsymbol{\lambda}_j],
\qquad
(\boldsymbol{x},t)\in\Gamma_{qj}\times[0,T].
\end{equation}
Here, $\mathcal{B}_{q}$ and $\mathcal{B}_{j}$ denote the interface operators associated with $\Omega_q$ and $\Omega_j$, respectively.  
 \eqref{eq:260825-07} can characterize the transmission conditions that couple the physical fields across $\Omega_{q}$ and $\Omega_{j}$ with $q \neq j$. 
 To avoid double counting, each interface residual is included only once, following the convention $q<j$.
Let $\llbracket \cdot \rrbracket$ denote the jump operator of a physical quantity across the interface.
For instance, under appropriate interfacial conditions, fluid systems may satisfy velocity continuity ~\cite{kundu2024fluid}, i.e., $\llbracket \boldsymbol{v} \rrbracket = \boldsymbol{0}$ and $\llbracket \boldsymbol{\sigma}\boldsymbol{n} \rrbracket = \boldsymbol{f}_{\Gamma}$, where $\boldsymbol{\sigma}$ denotes the Cauchy stress tensor, $\boldsymbol{n}$ represents the unit normal vector to the interface, and $\boldsymbol{f}_{\Gamma}$ is the interfacial force.
For heat conduction, the interface
conditions require
$\llbracket T\rrbracket=0$ and
$\llbracket k\nabla T\cdot\boldsymbol{n}
\rrbracket=0$, where $k$ denotes
thermal conductivity.
For Maxwell's equations, the tangential
fields satisfy
$\llbracket\boldsymbol{n}\times
\boldsymbol{E}\rrbracket=\boldsymbol{0}$
and
$\llbracket\boldsymbol{n}\times
\boldsymbol{H}\rrbracket=\boldsymbol{0}$
in the absence of surface currents
and under the standard electromagnetic
interface conditions.
These examples illustrate how the interface operators $\mathcal{B}_q$ and $\mathcal{B}_j$ can represent different transmission conditions within a unified heterogeneous-field formulation.

The parameterized residual function corresponding to \eqref{eq:260825-07} is defined as
\begin{equation}
\label{eq:260904-07}
\boldsymbol{\hat f}_{I, qj}
\left(
\boldsymbol{x},t;
\boldsymbol{\Theta};
\boldsymbol{\lambda}_q,\boldsymbol{\lambda}_j
\right)
=
\mathcal{B}_{q}
[\boldsymbol{\hat u}_q;\boldsymbol{\lambda}_q]
-
\mathcal{B}_{j}
[\boldsymbol{\hat u}_j;\boldsymbol{\lambda}_j],
\end{equation}
where $\boldsymbol{\Theta}=\left(\boldsymbol{\Theta}_1, \boldsymbol{\Theta}_2, \cdots,\boldsymbol{\Theta}_Q\right)$ denotes the collection of network parameters across all subdomains, and the interface residual depends only on $\boldsymbol{\Theta}_q$ and $\boldsymbol{\Theta}_j$.
Let
$\displaystyle
\boldsymbol{\hat f}_{D,q}(\boldsymbol x,t;\boldsymbol\Theta)
=
\boldsymbol{\hat u}_q\left(\boldsymbol x,t;\boldsymbol\Theta\right)
-
\boldsymbol u_q(\boldsymbol x,t)
$
denote the data residual in region $q$. For each
$q\in\mathcal Q$, define the region-associated residual
vector as
$ \displaystyle
\boldsymbol{f}_q(\boldsymbol{ u})
=
\left(
\boldsymbol{f}_{D,q},
\boldsymbol{f}_{P,q},
\left\{\boldsymbol{f}_{I,qj}\right\}_{
\substack{q<j\le Q\\ \Gamma_{qj}\neq\emptyset}}
\right).
$
Let $\Sigma_{qj}=\Gamma_{qj}\times(0,T)$.
The corresponding residual spaces are defined as
 $
\mathcal Y_{D,q}
 =L^2(\mathbb D_q;\mathbb R^{d_{u,q}})$,
$\mathcal Y_{P,q}
 =L^2(\mathbb D_q;\mathbb R^{d_{P,q}})$, and
$\mathcal Y_{I,qj}
 =L^2(\Sigma_{qj};\mathbb R^{d_{I,qj}})$,
where $d_{P,q}$ and $d_{I,qj}$ denote the numbers of
governing-equation and interface residual components,
respectively.
The region-associated residual
space is
$\displaystyle 
Y_q
=
\mathcal Y_{D,q}
\times\mathcal Y_{P,q}
\times
\prod_{\substack{q<j\le Q\\
                  \Gamma_{qj}\neq\emptyset}}
\mathcal Y_{I,qj}.
$
Thus,
the heterogeneous residual vector can be represented in the
product space
$
\mathcal Y=\prod_{q=1}^{Q}Y_q,
\quad
\boldsymbol{f}(\boldsymbol{u})
=
\left(
\boldsymbol{f}_1(\boldsymbol{ u}),
\boldsymbol{f}_2(\boldsymbol{  u}),
\cdots,
\boldsymbol{f}_Q(\boldsymbol{  u})
\right)
\in\mathcal Y,
$
equipped with the norm
\begin{equation}\label{eq:260920-01}
\left\|
 {\boldsymbol f}
\right\|_{\mathcal Y}^{2}
=
\sum_{q=1}^{Q}
\left(
\left\|
 {\boldsymbol f}_{D,q}
\right\|_{\mathcal Y_{D,q}}^{2}
+
\left\|
\hat{\boldsymbol f}_{P,q}
\right\|_{\mathcal Y_{P,q}}^{2}
\right)
+
\sum_{\substack{
1\leq q<j\leq Q\\
\Gamma_{qj}\neq\emptyset
}}
\left\|
 {\boldsymbol f}_{I,qj}
\right\|_{\mathcal Y_{I,qj}}^{2}.
\end{equation}
\vspace{-1cm}
\subsection{Loss Function for PGME-AWL}
Let
$D=\left\{(\boldsymbol{x} ,t ,\boldsymbol{u} )\right\} 
\subset \mathbb{D}\times\mathbb{R}^{d_u}$
denote the sparse observational dataset.
To account for spatial heterogeneity, the observations are
partitioned into subdomain-specific datasets
$
D_{D,q}
=
\left\{
(\boldsymbol{x},t,\boldsymbol{u})\in D
\mid \boldsymbol{x}\in\Omega_q
\right\}, q\in\mathcal{Q}.
$
Let
$D_{P,q}\subset\mathbb{D}_q$
and
$D_{I,qj}\subset\Sigma_{qj}$
denote the PDE collocation points within subdomain
$\Omega_q$ and the interface collocation points
on $\Gamma_{qj}$, respectively,
where
$\Sigma_{qj}=\Gamma_{qj}\times(0,T)$.
Consequently, heterogeneous field reconstruction is formulated
as a weighted-sum optimization problem involving multiple
loss objectives:
\begin{equation}\label{eq:260825-09}
\begin{aligned}
\min_{\boldsymbol{\Theta}}\,
\mathcal{L}(\boldsymbol{\Theta})
:=&
\sum_{q=1}^{Q}
\left[
w_{D,q}\mathcal{L}_{D,q}
(\boldsymbol{\Theta};D_{D,q})
+
w_{P,q}\mathcal{L}_{P,q}
(\boldsymbol{\Theta};D_{P,q})
\right]\\
&+
\sum_{\substack{1\le q<j\le Q\\
\Gamma_{qj}\neq\emptyset}}
w_{I,qj}\mathcal{L}_{I,qj}
(\boldsymbol{\Theta};D_{I,qj}),
\end{aligned}
\end{equation}
where $\mathcal{L}_{D,q}$, $\mathcal{L}_{P,q}$, and
$\mathcal{L}_{I,qj}$ denote the observational, PDE,
and interface losses, respectively.
The corresponding positive weights
$w_{D,q}$, $w_{P,q}$, and $w_{I,qj}$
control their relative contributions.
The loss formulation can be adapted to different
physical systems.
The individual loss components are evaluated as
empirical averages over the corresponding observation
and collocation points:
\begin{equation}\label{eq:260902-05}
\begin{aligned}
\mathcal{L}_{D,q}
(\boldsymbol{\Theta};D_{D,q})
&=
\frac{1}{|D_{D,q}|}
\sum_{(\boldsymbol{x},t,\boldsymbol{u})\in D_{D,q}}
\left\|
\hat{\boldsymbol{f}}_{D,q}
(\boldsymbol{x},t;\boldsymbol{\Theta})
\right\|_2^2,
\\
\mathcal{L}_{P,q}
(\boldsymbol{\Theta};D_{P,q})
&=
\frac{1}{|D_{P,q}|}
\sum_{(\boldsymbol{x},t)\in D_{P,q}}
\left\|
\hat{\boldsymbol{f}}_{P,q}
(\boldsymbol{x},t;\boldsymbol{\Theta})
\right\|_2^2,
\\
\mathcal{L}_{I,qj}
(\boldsymbol{\Theta};D_{I,qj})
&=
\frac{1}{|D_{I,qj}|}
\sum_{(\boldsymbol{x},t)\in D_{I,qj}}
\left\|
\hat{\boldsymbol{f}}_{I,qj}
(\boldsymbol{x},t;\boldsymbol{\Theta})
\right\|_2^2.
\end{aligned}
\end{equation}
Here, each loss component is included only when its
corresponding dataset is nonempty.

Let $\mathcal{S}=\left\{1,2,\cdots,S\right\}$ denote the index set of the loss components,  $\left\{\mathcal{L}_s\right\}_{s=1}^{S}$ is the
individual loss components, where
$\mathcal{L}_s^{(t)}$ represents the value of
the $s^{\text{th}}$ component at iteration $t$.
Owing to their distinct physical origins, these
components may exhibit substantial differences
in magnitude and evolving relative optimization
dynamics during training, e.g., $\mathcal{L}_{1}^{(t_1)}>\mathcal{L}_{2}^{(t_1)}$ but
$\mathcal{L}_{1}^{(t_2)}<\mathcal{L}_{2}^{(t_2)}$ for $t_1<t_2$.
Here, $\mathcal{L}_{s}^{(\star)}$ denote the $s^{\text{th}}$ loss
component  value at the $\star^{\text{th}}$ iteration in this paper.
Such heterogeneity makes manual trial-and-error weight tuning become impractical and motivate the adaptive weighting
mechanism developed below.
\subsection{PGME-AWL Framework Overview}
The proposed PGME-AWL framework integrates observational data and physical knowledge for heterogeneous field reconstruction, as illustrated in Fig.~\ref{fig:260927-01}. First, heterogeneous field reconstruction is formulated as a composite optimization problem incorporating observational data, PDE governing equations, and interface transmission conditions. A separate Fourier-feature-embedded neural network is constructed for each subdomain to approximate the corresponding physical field. Next, the MEAW mechanism computes cross-loss relative optimization deviations and employs their first- and second-order moments to regulate the direction and scale of adaptive weight adjustments, respectively. Finally, the updated loss weights are fed back into the composite objective for joint optimization.
\begin{figure*}[h]
\begin{center}
\includegraphics[width=18cm]{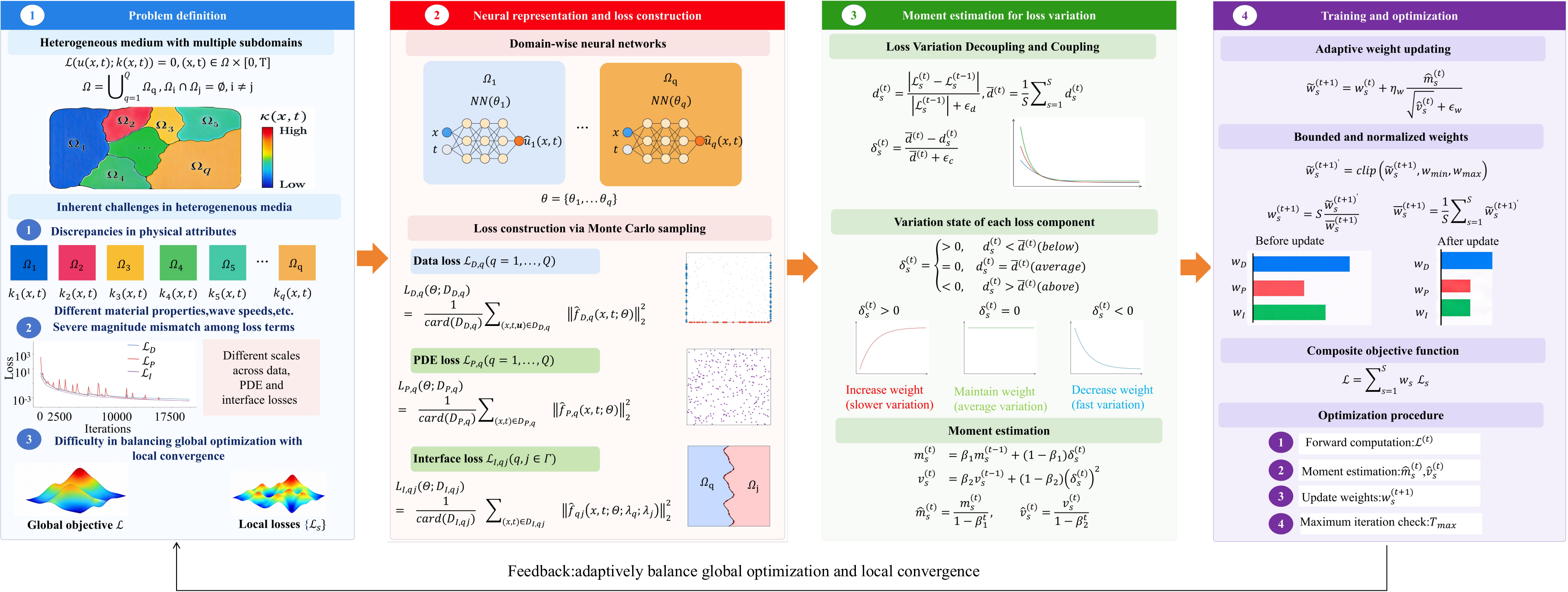}
\caption{PGME-AWL overall Framework}
\label{fig:260927-01}
\end{center}
\end{figure*}

\subsection{MEAW Mechanism and Decoupling-Coupling Training Strategy}
\label{sec:adaptive_weighting}
The loss terms $\left\{\mathcal{L}_s\right\}_{s=1}^{S}$ in
\eqref{eq:260825-09} exhibit heterogeneous scales and
time-varying relative magnitudes.
Thus, fixed or manually tuned weights may hinder the coordination between $\mathcal{L}_s$ and $\mathcal{L}$.
To address this issue, we develop a MEAW mechanism that estimates the
first- and second-order moments of relative loss variations to dynamically regulate $\left\{\mathcal{L}_s\right\}_{s=1}^{S}$ contributions to $\mathcal{L}$. 
 MEAW is detailed below.

\textbf{Loss Variation Decoupling and Coupling}:
Suppose
$\displaystyle
d_s^{(t)}
=
\frac{
\left|\mathcal{L}_s^{(t)}-\mathcal{L}_s^{(t-1)}\right|
}{
\left|\mathcal{L}_s^{(t-1)}\right|+\epsilon_d
}$
and
$\displaystyle
\bar d^{(t)}
=
\frac{1}{S}\sum_{s=1}^{S}d_s^{(t)} \ 
(\forall s\in \mathcal{S})$
denote the relative variation of the $s^{\text{th}}$ loss and the shared mean variation across all $\mathcal{L}_s^{(t)}$s, respectively. 
Here, $\epsilon_d>0$ is a small constant that ensures numerical stability when $\left|\mathcal{L}_s^{(t-1)}\right|$ approaches zero.
Let $\epsilon_{\star}>0$ denote a generic small constant introduced for numerical stability in this paper.
A coupling criterion is then introduced to characterize the relative
variation of each loss $\mathcal{L}_s$ to the shared
reference $\bar d^{(t)}$ through the normalized deviation:
\begin{equation}\label{eq:260917-01}
\delta_s^{(t)}=\displaystyle \frac{\bar d^{(t)}-d_s^{(t)}}
{\bar d^{(t)}+\epsilon_c}
\begin{cases}
>0, & d_s^{(t)}<\bar d^{(t)}
      \quad \text{(below)},\\
=0, & d_s^{(t)}=\bar d^{(t)}
      \quad \text{(average)},\\
<0, & d_s^{(t)}>\bar d^{(t)}
      \quad \text{(above)}.
\end{cases}\forall s\in \mathcal{S}.
\end{equation}
$\delta_s^{(t)}$ is constructed by comparing $d_s^{(t)}$ with the average variation $\bar{d}^{(t)}$, thereby enabling adaptive weight coordination based on cross-loss relative optimization deviations rather than solely on individual loss variations $d_s^{(t)}$.
 Accordingly, the independently
evolving loss components $\mathcal{L}_{s}$ are coupled through the shared reference
$\bar d^{(t)}$, providing a unified representation of their relative optimization states. 
Based on this coupling deviation \eqref{eq:260917-01}, moment estimation is further introduced to characterize the direction and scale of the loss variations for subsequent adaptive weight adjustment.

\textbf{Moment Estimation}:
Owing to $\delta_s^{(t)}$ characterizes only the instantaneous deviation of  $\mathcal{L}_{s}$ and easily fluctuate substantially across iterations.
Considering that adaptive weight adjustment requires the persistent direction and variation scale of such deviations across iterations, 
the first- and
second-order moments of $\delta_s^{(t)}$ are estimated as follows
\begin{equation}
\begin{aligned}
m_s^{(t)}
&=
\beta_1 m_s^{(t-1)}
+
(1-\beta_1)\delta_s^{(t)}\\
v_s^{(t)}
&=
\beta_2 v_s^{(t-1)}
+
(1-\beta_2)\left(\delta_s^{(t)}\right)^2
\end{aligned},
\quad
\forall s\in\mathcal{S},
\end{equation}
where $\beta_1,\beta_2\in[0,1)$ are smoothing coefficients. 
Here, the  bias-corrected moments 
\begin{equation}\label{eq:260904-04}
\hat m_s^{(t)}=
\frac{m_s^{(t)}}{1-\beta_1^t},
\qquad
\hat v_s^{(t)}=
\frac{v_s^{(t)}}{1-\beta_2^t},\quad  \forall s\in \mathcal{S}
\end{equation}
can be further obtained.

\textbf{Adaptive Weight Update}:
Let $w_s^{(t)}$ denote the weight associated with $\mathcal{L}_s^{(t)}$.
Based on the estimated direction and scale of its relative variation in \eqref{eq:260904-04}, 
the corresponding weight at iteration $t+1$  is obtained  as  
$\displaystyle 
\tilde w_s^{(t+1)}=
w_s^{(t)}+\eta_w
\frac{\hat m_s^{(t)}}
{\sqrt{\hat v_s^{(t)}}+\epsilon_w}(\forall s\in \mathcal{S})
$
where $\eta_w>0$ denotes the weight adaptation rate.
An excessively large $\tilde w_s^{(t+1)}$ may cause the corresponding loss component $\mathcal{L}_{s}$ to dominate $\mathcal{L}$, whereas an excessively small value may suppress its contribution.
Accordingly,
the appropriate weights are bounded as  
$
 \displaystyle \tilde w_s^{(t+1)^{'}}=\operatorname{clip}
\left(\tilde w_s^{(t+1)},w_{\min},w_{\max}\right) (\forall s\in\mathcal{S}),
$
where $0<w_{\min}<w_{\max}<\infty$ are the lower and upper bounds,
respectively. 
Owing to the fact that  composite objective optimization requires balancing the relative contributions of individual loss components rather than their aggregate weight scale, an additional common scaling of the weights would be redundant and may introduce unnecessary scale variations into the optimization. 
Accordingly, the bounded weights $\left\{\tilde w_s^{(t+1)^{'}}\right\}_{s=1}^{S}$ are normalized as 
$ 
w_s^{(t+1)}
=
\frac{S\tilde{w}_s^{(t+1)}}
{\sum_{j=1}^{S}\tilde{w}_j^{(t+1)}}(\forall s\in \mathcal{S}).$
Consequently, the updated weights
$\left\{w_s^{(t+1)}\right\}_{s\in\mathcal{S}}$ are fed back into the composite objective $\mathcal{L}$ in \eqref{eq:260825-09}, forming a closed-loop adaptive optimization process for PGME-AWL. 
The details of the decoupling-coupling training strategy are described in Algorithm \ref{alg:MEAW}.
\if false
\begin{algorithm}[h!]
\caption{MEAW strategy for adaptive weighting and optimization of PGME-AWL.}
\label{alg:MEAW}
\begin{algorithmic}
\STATE \textbf{Initialize} $(t=0)$ the maximum iteration $T_{\max}$,
network parameters $\boldsymbol{\Theta}^{(0)}$, loss weights
$w_s^{(0)}=1$, and moments $m_s^{(0)}=v_s^{(0)}=0$,
$\forall s\in\mathcal{S}$.
\STATE Set $\beta_1$, $\beta_2$, $\eta_w$, $w_{\min}$, $w_{\max}$,
$\epsilon_d$, $\epsilon_c$, and $\epsilon_w$.

\WHILE{$t<T_{\max}$}

\STATE Calculate the individual loss components
$\{\mathcal{L}_s^{(t)}\}_{s\in\mathcal{S}}$.

\IF{$t=0$}

\STATE Store $\{\mathcal{L}_s^{(0)}\}_{s\in\mathcal{S}}$ and construct
$\mathcal{L}^{(0)}$ in \eqref{eq:260825-09} with
$\{w_s^{(0)}\}_{s\in\mathcal{S}}$.

\STATE Train PGME-AWL to obtain
$\boldsymbol{\Theta}^{(1)}$ from $\boldsymbol{\Theta}^{(0)}$.

\ELSE

\STATE Calculate the relative loss variations
$\displaystyle
d_s^{(t)}
=
\frac{|\mathcal{L}_s^{(t)}-\mathcal{L}_s^{(t-1)}|}
{|\mathcal{L}_s^{(t-1)}|+\epsilon_d}$,
$\forall s\in\mathcal{S}$.

\STATE Construct the shared cross-loss reference
$\displaystyle
\bar d^{(t)}
=
\frac{1}{S}\sum_{s=1}^{S}d_s^{(t)}$.

\STATE Calculate the coupled deviations
$\displaystyle
\delta_s^{(t)}
=
\frac{\bar d^{(t)}-d_s^{(t)}}
{\bar d^{(t)}+\epsilon_c}$,
$\forall s\in\mathcal{S}$.

\STATE Estimate the first- and second-order moments
$\displaystyle
m_s^{(t)}
=
\beta_1m_s^{(t-1)}
+(1-\beta_1)\delta_s^{(t)}$
and
$\displaystyle
v_s^{(t)}
=
\beta_2v_s^{(t-1)}
+(1-\beta_2)(\delta_s^{(t)})^2$,
$\forall s\in\mathcal{S}$.

\STATE Obtain the bias-corrected moments
$\displaystyle
\hat m_s^{(t)}
=
\frac{m_s^{(t)}}{1-\beta_1^t}$
and
$\displaystyle
\hat v_s^{(t)}
=
\frac{v_s^{(t)}}{1-\beta_2^t}$,
$\forall s\in\mathcal{S}$.

\STATE Update the intermediate weights
$\displaystyle
\tilde w_s^{(t+1)}
=
w_s^{(t)}
+
\eta_w
\frac{\hat m_s^{(t)}}
{\sqrt{\hat v_s^{(t)}}+\epsilon_w}$,
$\forall s\in\mathcal{S}$.

\STATE Bound the intermediate weights
$\displaystyle
\tilde w_s^{(t+1)'}
=
\operatorname{clip}
\left(
\tilde w_s^{(t+1)},w_{\min},w_{\max}
\right)$,
$\forall s\in\mathcal{S}$.

\STATE Calculate
$\displaystyle
\overline{w}^{(t+1)}
=
\frac{1}{S}\sum_{s=1}^{S}
\tilde w_s^{(t+1)'}$.

\STATE Normalize the bounded weights
$\displaystyle
w_s^{(t+1)}
=
\frac{\tilde w_s^{(t+1)'}}
{\overline{w}^{(t+1)}}$,
$\forall s\in\mathcal{S}$.

\STATE Feed $\{w_s^{(t+1)}\}_{s\in\mathcal{S}}$ back into
\eqref{eq:260825-09} to construct $\mathcal{L}^{(t+1)}$.

\STATE Train PGME-AWL by solving
$\displaystyle
\hat{\boldsymbol{\Theta}}^{(t+1)}
=
\arg\min_{\boldsymbol{\Theta}}
\mathcal{L}^{(t+1)}(\boldsymbol{\Theta})$,
where $\boldsymbol{\Theta}$ is initialized by
$\boldsymbol{\Theta}^{(t)}$.

\ENDIF

\STATE $t\leftarrow t+1$.

\ENDWHILE

\STATE \textbf{Return} the optimized parameters
$\boldsymbol{\hat \Theta}^{(t)}$ and reconstructed physical field
$\hat{\boldsymbol{u}}
(\boldsymbol{x},t;\boldsymbol{\hat \Theta}^{(t)})$.

\end{algorithmic}
\end{algorithm}
\fi
\begin{algorithm}[h]
\caption{Decoupling-Coupling Training Strategy for PGME-AWL}
\label{alg:MEAW}
\begin{algorithmic}[1]

\STATE \textbf{Initialize:}
$\boldsymbol{\Theta}^{(0)}$,
$w_s^{(0)}=1$,
$m_s^{(0)}=v_s^{(0)}=0$,
$\forall s\in\mathcal{S}$,
and hyperparameters
$\beta_1,\beta_2,\eta_w,w_{\min},w_{\max},
\epsilon_d,\epsilon_c,\epsilon_w$.

\FOR{$t=0,1,\cdots,T_{\max}-1$}

\STATE Evaluate individual losses
$\left\{\mathcal{L}_s^{(t)}\right\}_{s\in\mathcal{S}}$.

\IF{$t>0$}

\STATE Compute inidividual relative variations $d_s^{(t)}$
and the shared reference $\bar d^{(t)}$.

\STATE Calculate coupled deviations
$\delta_s^{(t)}$, $\forall s\in\mathcal{S}$.

\STATE Estimate moments $m_s^{(t)}$, $v_s^{(t)}$
and obtain $\hat m_s^{(t)}$, $\hat v_s^{(t)}$.

\STATE Update, clip, and normalize the weights
to obtain $\left\{w_s^{(t+1)}\right\}_{s\in\mathcal{S}}$.

\ELSE

\STATE Set $w_s^{(1)}=w_s^{(0)}$,
$\forall s\in\mathcal{S}$.

\ENDIF

\STATE Construct the weighted objective
$\mathcal{L}\left(\boldsymbol{\Theta};
\boldsymbol{w}^{(t+1)}\right)$
using \eqref{eq:260825-09}.

\STATE Update network parameters
$\boldsymbol{\Theta}^{(t+1)}$
by minimizing
$\mathcal{L}\left(\boldsymbol{\Theta};
\boldsymbol{w}^{(t+1)}\right)$
from $\boldsymbol{\Theta}^{(t)}$.

\ENDFOR

\STATE \textbf{Return:}
Optimized parameters $\boldsymbol{\hat \Theta}^{(T_{\max})}$
and reconstructed physical field
$\hat{\boldsymbol{u}}
\left(\boldsymbol{x},t;\boldsymbol{\hat \Theta}^{(T_{\max})}\right)$.

\end{algorithmic}
\end{algorithm}
\begin{remark}\label{rem:260918-01}
The clipping and normalization operations ensure that
$
\underline w
\leq w_s^{(t+1)}
\leq \overline w,
\ 
\frac{1}{S}\sum_{s=1}^{S}w_s^{(t+1)}=1
(s\in\mathcal S)$, where
$
\underline w
=
\frac{S w_{\min}}
{w_{\min}+(S-1)w_{\max}},
\ 
\overline w
=
\frac{S w_{\max}}
{w_{\max}+(S-1)w_{\min}}.
$
Hence, the normalized weight vector satisfies
$\boldsymbol{w}^{(t+1)}\in\mathcal W$, where
$
\mathcal W :=
\left\{
\boldsymbol w\in\mathbb R^S:
\frac{1}{S}\sum_{s=1}^{S}w_s=1,\;
\underline w\leq w_s\leq\overline w,\;
\forall s\in\mathcal S
\right\}.
$
Since $\mathcal W$ is nonempty, closed, and bounded
in $\mathbb R^S$, it is compact.
For any fixed $\boldsymbol{\Theta}$,
the composite objective
$\mathcal L(\boldsymbol{\Theta};\cdot):
\mathcal W\rightarrow\mathbb R$
is continuous.
By the Weierstrass extreme value theorem,
there exists $\hat{\boldsymbol w}\in\mathcal W$
such that
\[
\mathcal L(\boldsymbol{\Theta};\hat{\boldsymbol w})
=
\min_{\boldsymbol w\in\mathcal W}
\mathcal L(\boldsymbol{\Theta};\boldsymbol w).
\]
\end{remark}
Since $0\leq d_s^{(t)}\leq S\bar d^{(t)}$,
\eqref{eq:260917-01} yields $1-S\leq\delta_s^{(t)}\leq1$,
ensuring bounded moment estimates.
Moreover, $\epsilon_d,\epsilon_c,\epsilon_w>0$
prevent zero denominators, while clipping
and normalization ensure bounded positive weights.
Based on the boundedness and compactness established above, the optimization and convergence properties of PGME-AWL are theoretically analyzed in the following.
{\subsection{Theoretical Analysis}
\label{sec:theoretical_analysis}
This section investigates the theoretical properties of PGME-AWL for heterogeneous physical-field reconstruction. We first characterize the well-posedness and stability of the reconstruction problem, followed by a conditional convergence analysis of PGME-AWL under smoothness, gradient compatibility, and gradient dominance assumptions.
\newtheorem{definition}{\bf Definition}

\begin{definition}[Residual-to-Solution Stability]
\label{assu:260905-01}
Suppose that the heterogeneous governing
system admits a solution
$\boldsymbol u\in\mathcal X$ satisfying
$\boldsymbol f(\boldsymbol u)=0$.
For any two admissible physical fields
$\boldsymbol v_1,\boldsymbol v_2\in\mathcal X$,
including neural-network approximations
with well-defined residuals, the following
stability estimate is assumed to hold:
\begin{equation}
\left\|
\boldsymbol v_1-\boldsymbol v_2
\right\|_{\mathcal X}
\leq
C_{\mathrm{st}}
\left\|
\boldsymbol f(\boldsymbol v_1)
-
\boldsymbol f(\boldsymbol v_2)
\right\|_{\mathcal Y},
\label{eq:heterogeneous_stability}
\end{equation}
where $0<C_{\mathrm{st}}<\infty$ is the
stability constant of the heterogeneous
governing system.
\end{definition}
\if false
Definition \ref{assu:260905-01} specifies that solution deviations are bounded proportionally
to the corresponding residual perturbations. 
Furthermore, we examine the completeness of the solution space and the continuity of the residual operator, which support the subsequent convergence analysis.
\fi

Definition~\ref{assu:260905-01}
establishes residual-to-solution stability,
which implies solution uniqueness and
bounds the reconstruction error by the
physical residual.
We next examine the completeness of
$\mathcal X$ and the continuity of
$\boldsymbol f$.
\begin{remark}
Since each $X_q=H^{r_q}(\mathbb D_q;\mathbb R^{d_{u,q}})$
is a Hilbert space, their finite product
$\mathcal X=\prod_{q=1}^{Q}X_q$
is complete, as noted in Remark \ref{rem:260920-01}.
 Thus, there exists a limit $\bar{\boldsymbol u}\in\mathcal X$  for any
Cauchy sequence
$\left\{
\hat{\boldsymbol{u}}(\cdot;\boldsymbol{\Theta}^{(n)})
\right\}_{n=1}^{\infty}
\subset\mathcal{X}$,
 such that
$$
\lim_{n\to\infty}
\|\hat{\boldsymbol{u}}\left(\cdot;\boldsymbol{\Theta}^{(n)}\right)-\bar{\boldsymbol u}\|_{\mathcal X}=0.
$$
\end{remark}
Note that the prescribed regularity indices $r_q$ ensure the
continuity of the heterogeneous residual operator on the admissible solution set:
$
\boldsymbol{u}^{(n)}\rightarrow\overline{\boldsymbol{u}}
\ \text{in }\mathcal{X}
\Longrightarrow
\boldsymbol{f}\left(\boldsymbol{u}^{(n)}\right)
\rightarrow
\boldsymbol{f}\left(\overline{\boldsymbol{u}}\right)
\ \text{in }\mathcal{Y}.
$
Besides, we further impose the following assumption on the
approximation capacity of the neural representation.
\newtheorem{assumption}{\textbf{Assumption}}
\begin{assumption}[Approximation Richness]\label{assum:260905-03}
For any $\varepsilon_{\mathrm{app}}>0$, there exists an admissible parameter
vector $\boldsymbol\Theta$ such that
\begin{equation}
\left\|
\hat{\boldsymbol u}\left(\cdot;\boldsymbol\Theta\right)-\boldsymbol u
\right\|_{\mathcal X}
<
\varepsilon_{\mathrm{app}}.
\end{equation}
\end{assumption}
Assumption \ref{assum:260905-03} specifies that
the neural representation can approximate the true
physical field arbitrarily well in $\mathcal X$.
We next analyze how MEAW coordinates $\mathcal{L}$ and $\mathcal{L}_{s}(\forall s\in\mathcal{S})$ to support stable physical-field reconstruction.
To analyze the descent behavior of the weighted objective $\mathcal{L}=\sum_{s=1}^{S}w_s\mathcal{L}_s$ in \eqref{eq:260825-09},
we first introduce the following smoothness assumption.
\begin{assumption}[$\gamma$-Smooth Loss Components]\label{assum:260910-01}
For each differentiable loss component
$\mathcal L_s(\boldsymbol\Theta)$, there exists a constant $\gamma_s>0$ such that,
for any $\boldsymbol\Theta_1,\boldsymbol\Theta_2$,
$$
\left\|
\nabla \mathcal L_s(\boldsymbol\Theta_1)
-
\nabla \mathcal L_s(\boldsymbol\Theta_2)
\right\|
\leq
\gamma_s
\left\|
\boldsymbol\Theta_1-\boldsymbol\Theta_2
\right\|.
$$
\end{assumption}
To characterize the descent behavior of $\sum_{s=1}^{S}w_s\mathcal{L}_s$,
we consider a gradient-descent update with
the adaptive weights held fixed at each iteration $t$.
By the uniform weight bound in
Remark~\ref{rem:260918-01},
$
\gamma^{(t)}
=\sum_{s=1}^{S}w_s^{(t)}\gamma_s
\leq \overline{w}\sum_{s=1}^{S}\gamma_s
:=\overline{\gamma}.
$
This uniform smoothness bound leads to
the following descent result.

\newtheorem{theorem}{\textbf{Theorem}}
\begin{theorem}[Descent of the Current Weighted Objective]\label{The1:260901}
 Suppose Assumption \ref{assum:260910-01} holds
and $\boldsymbol\Theta$ are updated by
\begin{equation}\label{eq:260910-para-update}
    \displaystyle \boldsymbol\Theta^{(t+1)}
=
\boldsymbol\Theta^{(t)}
-
\eta_{\Theta}
\nabla\mathcal L^{(t)}\left(\boldsymbol\Theta^{(t)}\right).
\end{equation}
For any $0<\eta_{\Theta}\leq 1/\overline\gamma$,
the current weighted objective $\mathcal{L}^{(t)}=\sum_{s=1}^{S}w_s^{(t)}\mathcal{L}_s$ satisfies
\[
\mathcal L^{(t)}\left(\boldsymbol\Theta^{(t+1)}\right)
\leq
\mathcal L^{(t)}\left(\boldsymbol\Theta^{(t)}\right)
-
\frac{\eta_{\Theta}}{2}
\left\|
\nabla\mathcal L^{(t)}
\left(\boldsymbol\Theta^{(t)}\right)
\right\|^2.
\]
\end{theorem}

\begin{proof}
Assumption~\ref{assum:260910-01} yields the following quadratic upper bound:
\begin{equation}\notag
\begin{aligned}
\mathcal L_s\left(\boldsymbol\Theta^{(t+1)}\right)
\leq\;&
\mathcal L_s\left(\boldsymbol\Theta^{(t)}\right)
+
\nabla\mathcal L_s\left(\boldsymbol\Theta^{(t)}\right)^{\top}
\left(
\boldsymbol\Theta^{(t+1)}-\boldsymbol\Theta^{(t)}
\right)\\
&+
\frac{\gamma_s}{2}
\left\|
\boldsymbol\Theta^{(t+1)}-\boldsymbol\Theta^{(t)}
\right\|^2 .
\end{aligned}
\label{eq:260910-02}
\end{equation}
and 
\begin{equation}\label{eq:260910-01}
\begin{aligned}
\mathcal L^{(t)}\left(\boldsymbol\Theta^{(t+1)}\right)
\leq\;&
\mathcal L^{(t)}\left(\boldsymbol\Theta^{(t)}\right)
+
\nabla\mathcal L^{(t)}\left(\boldsymbol\Theta^{(t)}\right)^{\top}
\left(
\boldsymbol\Theta^{(t+1)}-\boldsymbol\Theta^{(t)}
\right)\\
&+
\frac{\gamma^{(t)}}{2}
\left\|
\boldsymbol\Theta^{(t+1)}-\boldsymbol\Theta^{(t)}
\right\|^2.
\end{aligned}
\end{equation}
Here, 
$\displaystyle \nabla \mathcal L^{(t)}\left(\boldsymbol\Theta^{(t)}\right)
=
\sum_{s=1}^{S}
w_s^{(t)}
\nabla \mathcal L_s\left(\boldsymbol\Theta^{(t)}\right)$ .
The network parameters are updated according to \eqref{eq:260910-para-update}.
Substituting \eqref{eq:260910-para-update} into \eqref{eq:260910-01} yields
\begin{equation}\notag
\begin{aligned}
\mathcal L^{(t)}
\left(\boldsymbol\Theta^{(t+1)}\right)
\leq\;&
\mathcal L^{(t)}
\left(\boldsymbol\Theta^{(t)}\right)
-
\eta_{\Theta}
\left(
1-\frac{\eta_{\Theta}\gamma^{(t)}}{2}
\right)
\left\|
\nabla\mathcal L^{(t)}
\left(\boldsymbol\Theta^{(t)}\right)
\right\|^2.
\end{aligned}
\label{eq:260910-07}
\end{equation}
Therefore, there exist 
$  0<\eta_{\Theta}\leq1/\overline \gamma$
ensures
$\displaystyle 1-\frac{\eta_{\Theta}\gamma^{(t)}}{2}
\geq
1/2$.
Consequently,
\begin{equation}
\mathcal L^{(t)}
\left(\boldsymbol\Theta^{(t+1)}\right)
\leq
\mathcal L^{(t)}
\left(\boldsymbol\Theta^{(t)}\right)
-
\frac{\eta_{\Theta}}{2}
\left\|
\nabla\mathcal L^{(t)}
\left(\boldsymbol\Theta^{(t)}\right)
\right\|^2.
\label{eq:260910-11}
\end{equation}
\end{proof}
Thus, for any fixed adaptive weight 
$\boldsymbol w^{(t)}$ and
$0<\eta_{\Theta}\leq 1/\overline{\gamma}$,
Theorem~\ref{The1:260901} guarantees sufficient
descent of the current weighted objective
$\mathcal L^{(t)}$.
However, sufficient descent under fixed weights does not guarantee monotonic descent of the time-varying weighted objective as the weights evolve during training.
Moreover, descent of the composite objective $\mathcal L$ does not necessarily imply convergence of individual loss components $\mathcal L_s$, as their gradients may conflict during optimization.
To examine their collective behavior,
we define the auxiliary unweighted aggregate loss
\[
\mathcal F(\boldsymbol\Theta)
=
\sum_{s=1}^{S}\mathcal L_s(\boldsymbol\Theta),
\qquad
\nabla\mathcal F(\boldsymbol\Theta)
=
\sum_{s=1}^{S}
\nabla\mathcal L_s(\boldsymbol\Theta).
\]
We then introduce a gradient-compatibility
condition to characterize the interaction
among individual loss gradients.
\begin{assumption}[Gradient compatibility]
\label{assum:260910-02}
There exists a constant $\kappa>0$
such that, for all $t=0,1, \cdots,T_{\max}-1$,
the sequences of  weights $\left\{\boldsymbol w^{(t)}\right\}_{t=0}^{T_{\max}-1}$ and network parameters $\left\{\boldsymbol\Theta^{(t)}\right\}_{t=0}^{T_{\max}-1}$ generated by PGME-AWL satisfy
\begin{equation}
\left\langle
\nabla\mathcal F\left(\boldsymbol\Theta^{(t)}\right),
\nabla\mathcal L^{(t)}\left(\boldsymbol\Theta^{(t)}\right)
\right\rangle
\geq
\kappa\sum_{s=1}^{S}
\left\|
\nabla\mathcal L_s\left(\boldsymbol\Theta^{(t)}\right)
\right\|^2.\label{eq:260910-16}
\end{equation}
\end{assumption}
Accordingly, if there exists at least one $s\in\mathcal{S}$ such that
$\nabla\mathcal{L}_s(\boldsymbol{\Theta})\neq\boldsymbol{0}$, then
$ \displaystyle 
\sum_{s=1}^{S}
\left\|
\nabla\mathcal{L}_s(\boldsymbol{\Theta})
\right\|^2
>0.
$
By Assumption~\ref{assum:260910-02}, this implies
$\displaystyle
\left\langle
\nabla\mathcal{F}(\boldsymbol{\Theta}),
\nabla\mathcal{L}^{(t)}(\boldsymbol{\Theta})
\right\rangle
>0.
$
Hence, $-\nabla\mathcal{L}^{(t)}(\boldsymbol{\Theta})$ is a strict
descent direction for $\mathcal{F}(\boldsymbol{\Theta})$ whenever
$
\exists\,s\in\mathcal{S}
\ \text{such that} \ 
\nabla\mathcal{L}_s(\boldsymbol{\Theta})\neq\boldsymbol{0}.
$
To further clarify the applicability of
Assumption~\ref{assum:260910-02} to MEAW,
let
$\boldsymbol{g}_s^{(t)}
=\nabla\mathcal{L}_s\left(\boldsymbol{\Theta}^{(t)}\right)$.
According to Remark~\ref{rem:260918-01},
the adaptive weights generated by MEAW
satisfy $w_s^{(t)}\geq\underline{w}>0$.
Consequently,
$$
\left\langle
\nabla\mathcal{F}\left(\boldsymbol{\Theta}^{(t)}\right),
\nabla\mathcal{L}^{(t)}
\left(\boldsymbol{\Theta}^{(t)}\right)
\right\rangle \notag
=
\sum_{s=1}^{S}w_s^{(t)}
\left\|\boldsymbol{g}_s^{(t)}\right\|^2
+
\sum_{i\neq j}w_j^{(t)}
\left\langle
\boldsymbol{g}_i^{(t)},
\boldsymbol{g}_j^{(t)}
\right\rangle.
$$
If the weighted cross-gradient interactions
satisfy
$
\sum_{i\neq j}w_j^{(t)}
\left\langle
\boldsymbol{g}_i^{(t)},
\boldsymbol{g}_j^{(t)}
\right\rangle
\geq
-\rho\sum_{s=1}^{S}
\left\|\boldsymbol{g}_s^{(t)}\right\|^2,
$
for all iterations and some
$0\leq\rho<\underline{w}$,
then Assumption~\ref{assum:260910-02}
holds with
$\kappa=\underline{w}-\rho>0$.
This sufficient condition allows
conflicting individual loss gradients,
provided that their weighted interactions
remain sufficiently bounded. Under Assumption~\ref{assum:260910-02},
the following theorem establishes
the conditional convergence of
individual loss gradients.
\begin{theorem}[Conditional  Convergence of Individual Loss Gradients]
\label{theorem:260910-02}
Suppose Assumptions~\ref{assum:260910-01} and
\ref{assum:260910-02} hold.
 Let $\gamma_{\mathcal F}=\sum_{s=1}^{S}\gamma_s$ and 
$
\eta_{\max}=
\frac{2\kappa}
{\gamma_{\mathcal F}S\overline{w}^{\,2}}
$.
Then, for any step size
$0<\eta_{\Theta}<\eta_{\max}$,
$\left\{\boldsymbol{\Theta}^{(t)}\right\}_{t=0}^{\infty}$
satisfies
$\displaystyle 
\sum_{t=0}^{\infty}\sum_{s=1}^{S}
\left\|
\nabla\mathcal L_s\left(\boldsymbol\Theta^{(t)}\right)
\right\|^2
<\infty.
$
Consequently,
$\displaystyle
\lim_{t\to\infty}
\left\|
\nabla\mathcal L_s\left(\boldsymbol\Theta^{(t)}\right)
\right\|
=0 \ 
(\forall s\in\mathcal S).
$
\end{theorem}
{\begin{proof}
Under Assumption~\ref{assum:260910-01}, $\mathcal{F}$ is
$\gamma_{\mathcal F}$-smooth.
Hence,
\begin{equation}\notag
\begin{aligned}
\mathcal F\left(\boldsymbol\Theta^{(t+1)}\right)
\leq\;&
\mathcal F\left(\boldsymbol\Theta^{(t)}\right)
+
\nabla\mathcal F\left(\boldsymbol\Theta^{(t)}\right)^{\top}
\left(
\boldsymbol\Theta^{(t+1)}
-
\boldsymbol\Theta^{(t)}
\right)
\\
&+
\frac{\gamma_{\mathcal F}}{2}
\left\|
\boldsymbol\Theta^{(t+1)}
-
\boldsymbol\Theta^{(t)}
\right\|^2.
\end{aligned}
\label{eq:260910-20}
\end{equation}
Using the parameter update \eqref{eq:260910-para-update} yields
\begin{equation}\label{eq:260910-21}
\begin{aligned}
\mathcal F\left(\boldsymbol\Theta^{(t+1)}\right)
\leq\;&
\mathcal F\left(\boldsymbol\Theta^{(t)}\right)
-
\eta_{\Theta}
\left\langle
\nabla\mathcal F\left(\boldsymbol\Theta^{(t)}\right),
\nabla\mathcal L^{(t)}\left(\boldsymbol\Theta^{(t)}\right)
\right\rangle
\\
&+
\frac{\gamma_{\mathcal F}\eta_{\Theta}^2}{2}
\left\|
\nabla\mathcal L^{(t)}
\left(\boldsymbol\Theta^{(t)}\right)
\right\|^2.
\end{aligned}
\end{equation}
\if false
By Assumption~\ref{assum:260910-02},
$$
\left\langle
\nabla\mathcal F\left(\boldsymbol\Theta^{(t)}\right),
\nabla\mathcal L^{(t)}\left(\boldsymbol\Theta^{(t)}\right)
\right\rangle
\geq
\kappa
\sum_{s=1}^{S}
\left\|
\nabla\mathcal L_s\left(\boldsymbol\Theta^{(t)}\right)
\right\|^2
$$
can be obtained with $\boldsymbol{\Theta}^{(t)}$. \fi
Accoding to the Cauchy--Schwarz
inequality, the bound of weighted-gradient $\left\|
\nabla\mathcal L^{(t)}
\left(\boldsymbol\Theta^{(t)}\right)
\right\|^2$ is given as follows:
\begin{equation}\notag
\begin{aligned}
\left\|
\nabla\mathcal L^{(t)}
\left(\boldsymbol\Theta^{(t)}\right)
\right\|^2=
\left\|
\sum_{s=1}^{S}
w_s^{(t)}
\nabla\mathcal L_s\left(\boldsymbol\Theta^{(t)}\right)
\right\|^2\leq
S\overline w^2
\sum_{s=1}^{S}
\left\|
\nabla\mathcal L_s\left(\boldsymbol\Theta^{(t)}\right)
\right\|^2.
\end{aligned}
\end{equation}
Consequently, based on the above-mentioned \eqref{eq:260910-16} and \eqref{eq:260910-21}, there exists a constant $c>0$ such that
\begin{equation}
\mathcal F\left(\boldsymbol\Theta^{(t+1)}\right)
\leq
\mathcal F\left(\boldsymbol\Theta^{(t)}\right)
-
c
\sum_{s=1}^{S}
\left\|
\nabla\mathcal L_s\left(\boldsymbol\Theta^{(t)}\right)
\right\|^2, \label{eq:260910-25}
\end{equation}
where $ \displaystyle c=\eta_{\Theta}
\left(
\kappa
-
\frac{\gamma_{\mathcal F}\eta_{\Theta}
S\overline w^2}{2}
\right)
$.
\if false
Note that $\mathcal F\left(\boldsymbol\Theta\right)\geq0$.
Since $\mathcal F\left(\boldsymbol\Theta\right)
=\sum_{s=1}^{S}\mathcal L_s\left(\boldsymbol\Theta\right)
\geq 0$, \fi
Summing \eqref{eq:260910-25} over
$t=0,\ldots,T-1$ and using
$\mathcal F(\boldsymbol\Theta)\geq 0$, we obtain
\begin{equation}
\begin{aligned}
c\sum_{t=0}^{T-1}\sum_{s=1}^{S}
\left\|
\nabla\mathcal L_s
\left(\boldsymbol\Theta^{(t)}\right)
\right\|^2
&\leq
\mathcal F\left(\boldsymbol\Theta^{(0)}\right)
-
\mathcal F\left(\boldsymbol\Theta^{(T)}\right)\\
&\leq
\mathcal F\left(\boldsymbol\Theta^{(0)}\right).
\end{aligned}
\end{equation}
Letting $T\to\infty$ and noting that $c>0$,
we obtain
$$
\sum_{t=0}^{\infty}\sum_{s=1}^{S}
\left\|
\nabla\mathcal L_s
\left(\boldsymbol\Theta^{(t)}\right)
\right\|^2
<\infty,
$$ it follows that
$$
\lim_{t\to\infty}
\left\|
\nabla\mathcal L_s
\left(\boldsymbol\Theta^{(t)}\right)
\right\|=0,
\quad \forall s\in\mathcal S.
$$
\end{proof}}
To establish convergence of $\mathcal{L}_{s}$ values
to their minima $\mathcal L_{s,\min}$, we introduce the following local
gradient-dominance condition along the  
sequence $\left\{\boldsymbol\Theta^{(t)}\right\}_{t\geq0}$
generated by PGME-AWL.
\begin{assumption}[Local Polyak–Łojasiewicz Condition]
\label{assum:260910-03}
For each loss component $\mathcal L_s$, there exists a constant
$\mu_s>0$ such that, along the  
sequence $\{\boldsymbol\Theta^{(t)}\}_{t\geq0}$
generated by PGME-AWL,
\begin{equation}\notag
\frac{1}{2}
\left\|
\nabla\mathcal L_s(\boldsymbol\Theta)
\right\|^2
\geq
\mu_s
\left(
\mathcal L_s\left(\boldsymbol\Theta\right)
-
\mathcal L_{s,\min}
\right),
\label{eq:260910-26}
\end{equation}
\end{assumption}
Under Assumption~\ref{assum:260910-03}, we have
\begin{equation}
0
\leq
\mathcal L_s\left(\boldsymbol\Theta^{(t)}\right)
-
\mathcal L_{s,\min}
\leq
\frac{1}{2\mu_s}
\left\|
\nabla\mathcal L_s
\left(\boldsymbol\Theta^{(t)}\right)
\right\|^2.
\label{eq:260910-27}
\end{equation}
According to Theorem~\ref{theorem:260910-02},
$\left\|\nabla\mathcal L_s\left(\boldsymbol\Theta^{(t)}\right)\right\|\rightarrow0$ as
$t\rightarrow\infty$. Therefore, \eqref{eq:260910-27} yields
\begin{equation}
\lim_{t\rightarrow\infty}
\left(
\mathcal L_s\left(\boldsymbol\Theta^{(t)}\right)
-
\mathcal L_{s,\min}
\right)
=
0,
\qquad
\forall s\in\mathcal{S}.
\label{eq:260910-28}
\end{equation}\if false
Hence, each individual loss component converges to its attainable
minimum along the iterates generated by PGME-AWL.
Correspondingly, the parameter sequence
$\left\{\boldsymbol\Theta^{(t)}\right\}_{t=0}^{\infty}$ induces the reconstructed
physical-field sequence
$
\left\{
\hat{\boldsymbol u}
\left(\cdot;\boldsymbol\Theta^{(t)}\right)
\right\}_{t=0}^{\infty}.
$
If $\mathcal L_{s,\min}=0$ for all $s\in\mathcal S$,
then
$
\lim_{t\to\infty}
\mathcal L_s\left(\boldsymbol\Theta^{(t)}\right)=0,
\qquad \forall s\in\mathcal S.
$
To relate the convergence of empirical losses
to the accuracy of physical-field reconstruction,
the following sampling consistency condition
is introduced.\fi
By \eqref{eq:260910-28},
if $\mathcal L_{s,\min}=0$ for all $s\in\mathcal S$,
then
$\mathcal L_s\left(\boldsymbol\Theta^{(t)}\right)\to0$
as $t\to\infty$.
To relate this convergence to the accuracy of
$\hat{\boldsymbol u}^{(t)}=: \hat{\boldsymbol u}\left(\cdot;\boldsymbol\Theta^{(t)}\right)$,
we introduce the following sampling consistency condition.

\begin{assumption}[Sampling Consistency]
\label{assum:261106-01}
There exist a constant $C_{\mathrm{sam}}>0$
and a nonnegative sequence
$\left\{\varepsilon_{\mathrm{sam}}^{(t)}\right\}_{t\geq0}$
with $\varepsilon_{\mathrm{sam}}^{(t)}\to0$
such that, for all $t\geq0$,
\begin{equation}
\left\|
\boldsymbol {\hat f}\left(\hat{\boldsymbol u}^{(t)}\right)
\right\|_{\mathcal Y}^{2}
\leq
C_{\mathrm{sam}}
\sum_{s=1}^{S}
\mathcal L_s\left(\boldsymbol\Theta^{(t)}\right)
+
\varepsilon_{\mathrm{sam}}^{(t)}.
\label{eq:sampling_bound}
\end{equation}
\end{assumption}Under Assumption~\ref{assum:261106-01},
$\sum_{s=1}^{S}
\mathcal L_s(\boldsymbol\Theta^{(t)})\to0$
implies
$\|\boldsymbol {\hat f}\left(\hat{\boldsymbol u}^{(t)}\right)\|_{\mathcal Y}\to0$.
However, $\varepsilon_{\mathrm{sam}}^{(t)}\to0$
is not guaranteed by fixed collocation points.
Thus, \eqref{eq:sampling_bound} provides
a conditional guarantee of continuous residual convergence.

\begin{theorem}[Conditional Convergence of Physical-Field Reconstruction]
\label{theorem:260910-03}
Under Definition~\ref{assu:260905-01},
suppose that the conditions of
Theorem~\ref{theorem:260910-02}
and Assumptions~\ref{assum:260910-03}
and~\ref{assum:261106-01} hold.
If the local gradient-dominance condition
holds with $\mathcal L_{s,\min}=0$
for all $s\in\mathcal S$, then the
sequence $\hat{\boldsymbol u}^{(t+1)}=
\hat{\boldsymbol u}
\left(
\cdot;\boldsymbol\Theta^{(t+1)}
\right)$ of physical fields reconstructed
by PGME-AWL satisfies
\begin{equation}
\lim_{t\to\infty}
\left\|
\hat{\boldsymbol u}^{(t)}
-\boldsymbol u
\right\|_{\mathcal X}=0.
\label{eq:260910-33}
\end{equation}
\end{theorem}

\begin{proof}
PGME-AWL generates coupled sequences
of adaptive weights
$\left\{\boldsymbol w^{(t)}\right\}_{t\geq0}$
and network parameters
$\left\{\boldsymbol\Theta^{(t)}\right\}_{t\geq0}$
through alternating updates:
\begin{equation}
\begin{aligned}
\boldsymbol w^{(t+1)}
&=
\mathcal U_w
\left(
\boldsymbol w^{(t)},
\boldsymbol\Theta^{(t)}
\right),\\
\boldsymbol\Theta^{(t+1)}
&=
\boldsymbol\Theta^{(t)}
-\eta_\Theta
\nabla_{\boldsymbol\Theta}
\mathcal L^{(t+1)}
\left(\boldsymbol\Theta^{(t)}\right),
\end{aligned}
\end{equation}
where $\mathcal U_w$ denotes the adaptive-weight update rule, defined in section \ref{sec:adaptive_weighting}.
The updated weights $w_s^{(t+1)}$ regulate the contribution
of the $s^{\text{th}}$ loss gradient
$\nabla_{\boldsymbol\Theta}\mathcal L_s$
to the parameter update, which determines the reconstructed physical field
$\hat{\boldsymbol u}^{(t+1)}$.

By Theorem~\ref{theorem:260910-02},
the coupled iterations satisfy
$
\lim_{t\to\infty}
\left\|
\nabla_{\boldsymbol\Theta}
\mathcal L_s
\left(\boldsymbol\Theta^{(t)}\right)
\right\|=0,
\  \forall s\in\mathcal S.
$
Under Assumption~\ref{assum:260910-03},
with $\mathcal L_{s,\min}=0$,
we obtain
$\displaystyle 
\lim_{t\to\infty}
\mathcal L_s
\left(\boldsymbol\Theta^{(t)}\right)
=0,
\ \forall s\in\mathcal S.
$
Since the adaptive weights satisfy
$0<\underline w\leq w_s^{(t)}
\leq\overline w$, we have
\begin{equation}\notag
0\leq
\mathcal L^{(t)}
\left(\boldsymbol\Theta^{(t)}\right)
=
\sum_{s=1}^{S}
w_s^{(t)}
\mathcal L_s
\left(\boldsymbol\Theta^{(t)}\right)
\leq
\overline w
\sum_{s=1}^{S}
\mathcal L_s
\left(\boldsymbol\Theta^{(t)}\right).
\end{equation}
Therefore,
$\displaystyle
\lim_{t\to\infty}
\mathcal L^{(t)}
\left(\boldsymbol\Theta^{(t)}\right)=0.
$
Furthermore, the positive lower bound
on the adaptive weights yields
$\displaystyle
\sum_{s=1}^{S}
\mathcal L_s
\left(\boldsymbol\Theta^{(t)}\right)
\leq
\frac{1}{\underline w}
\mathcal L^{(t)}
\left(\boldsymbol\Theta^{(t)}\right).
$

By Assumption~\ref{assum:261106-01},
the physical residual associated with
each reconstructed field satisfies
\begin{equation}
\label{eq:260910-42}
\left\|
\boldsymbol{\hat f}
\left(\hat{\boldsymbol u}^{(t)}\right)
\right\|_{\mathcal Y}
\leq
\sqrt{
\frac{C_{\mathrm{sam}}}{\underline w}
\mathcal L^{(t)}
\left(\boldsymbol\Theta^{(t)}\right)
+
\varepsilon_{\mathrm{sam}}^{(t)}
}.
\end{equation}
Since
$\mathcal L^{(t)}
(\boldsymbol\Theta^{(t)})\to0$
and
$\varepsilon_{\mathrm{sam}}^{(t)}\to0$,
we obtain
$\displaystyle
\lim_{t\to\infty}
\left\|
\boldsymbol{\hat f}
\left(\hat{\boldsymbol u}^{(t)}\right)
\right\|_{\mathcal Y}=0.
$

By Definition~\ref{assu:260905-01},
the reconstruction error of the
PGME-AWL-generated physical field
satisfies
\begin{equation}
\left\|
\hat{\boldsymbol u}^{(t)}
-\boldsymbol u
\right\|_{\mathcal X}
\leq
C_{\mathrm{st}}
\left\|
\boldsymbol{\hat f}
\left(\hat{\boldsymbol u}^{(t)}\right)
\right\|_{\mathcal Y}.
\label{eq:260910-44}
\end{equation}
Combining \eqref{eq:260910-42}
and \eqref{eq:260910-44} gives
$$
\left\|
\hat{\boldsymbol u}^{(t)}
-\boldsymbol u
\right\|_{\mathcal X}
\leq
C_{\mathrm{st}}
\sqrt{
\frac{C_{\mathrm{sam}}}{\underline w}
\mathcal L^{(t)}
\left(\boldsymbol\Theta^{(t)}\right)
+
\varepsilon_{\mathrm{sam}}^{(t)}
}.
$$
Taking $t\to\infty$ yields
\begin{equation}
\lim_{t\to\infty}
\left\|
\hat{\boldsymbol u}^{(t)}
-\boldsymbol u
\right\|_{\mathcal X}=0,
\end{equation}
which completes the proof.
\end{proof}
\if false
\begin{theorem}[Conditional Convergence of Physical-Field Reconstruction]
\label{theorem:260910-03}
Under Definition~\ref{assu:260905-01},
suppose that the conditions of
Theorem~\ref{theorem:260910-02}
and Assumptions~\ref{assum:260910-03}
and~\ref{assum:261106-01} hold.
If the local gradient-dominance condition
holds with $\mathcal L_{s,\min}=0$
for all $s\in\mathcal S$, then the
sequence of physical fields generated
by PGME-AWL satisfies
\begin{equation}
\lim_{t\to\infty}
\left\|
\hat{\boldsymbol u}^{(t)}
-\boldsymbol u
\right\|_{\mathcal X}=0.
\label{eq:260910-33}
\end{equation}
\end{theorem}

\begin{proof}
Starting from the initial network parameters
$\boldsymbol\Theta^{(0)}$ and adaptive weights
$\boldsymbol w^{(0)}$, PGME-AWL performs
the following coupled updates:
\begin{equation}
\begin{aligned}
\boldsymbol w^{(t+1)}
&=
\mathcal U_w
\left(
\boldsymbol w^{(t)},
\boldsymbol\Theta^{(t)}
\right),\\
\boldsymbol\Theta^{(t+1)}
&=
\boldsymbol\Theta^{(t)}
-\eta_\Theta
\nabla_{\boldsymbol\Theta}
\mathcal L^{(t+1)}
\left(\boldsymbol\Theta^{(t)}\right).
\end{aligned}
\end{equation}
Here, $\mathcal U_w$ denotes the
adaptive-weight update rule.

Each parameter update induces a new
reconstructed physical field:
\begin{equation}
\hat{\boldsymbol u}^{(t+1)}
=
\hat{\boldsymbol u}
\left(
\cdot;\boldsymbol\Theta^{(t+1)}
\right).
\label{eq:field_iteration}
\end{equation}
Consequently, the coupled iterations
generate a sequence of reconstructed
fields
$\{\hat{\boldsymbol u}^{(t)}\}_{t\geq0}$
in the admissible function space
$\mathcal X$.

By Theorem~\ref{theorem:260910-02},
the coupled iterations satisfy
\begin{equation}
\lim_{t\to\infty}
\left\|
\nabla\mathcal L_s
\left(\boldsymbol\Theta^{(t)}\right)
\right\|=0,
\qquad \forall s\in\mathcal S.
\end{equation}
Under the local gradient-dominance
condition with
$\mathcal L_{s,\min}=0$,
we obtain
\begin{equation}
\lim_{t\to\infty}
\mathcal L_s
\left(\boldsymbol\Theta^{(t)}\right)
=0,
\qquad \forall s\in\mathcal S.
\label{eq:individual_loss_convergence}
\end{equation}

Since the adaptive weights satisfy
$0<\underline w\leq w_s^{(t)}
\leq\overline w$, the weighted
objective obeys
\begin{equation}
0\leq
\mathcal L^{(t)}
\left(\boldsymbol\Theta^{(t)}\right)
\leq
\overline w
\sum_{s=1}^{S}
\mathcal L_s
\left(\boldsymbol\Theta^{(t)}\right).
\end{equation}
Therefore,
\begin{equation}
\lim_{t\to\infty}
\mathcal L^{(t)}
\left(\boldsymbol\Theta^{(t)}\right)=0.
\end{equation}

Furthermore, the positive lower bound
on the adaptive weights gives
\begin{equation}
\sum_{s=1}^{S}
\mathcal L_s
\left(\boldsymbol\Theta^{(t)}\right)
\leq
\frac{1}{\underline w}
\mathcal L^{(t)}
\left(\boldsymbol\Theta^{(t)}\right).
\end{equation}
By Assumption~\ref{assum:261106-01},
the physical residual of each
reconstructed field satisfies
\begin{equation}
\left\|
\boldsymbol{\hat f}
\left(\hat{\boldsymbol u}^{(t)}\right)
\right\|_{\mathcal Y}
\leq
\sqrt{
\frac{C_{\mathrm{sam}}}{\underline w}
\mathcal L^{(t)}
\left(\boldsymbol\Theta^{(t)}\right)
+
\varepsilon_{\mathrm{sam}}^{(t)}
}.
\label{eq:260910-42}
\end{equation}
Since
$\mathcal L^{(t)}
(\boldsymbol\Theta^{(t)})\to0$
and
$\varepsilon_{\mathrm{sam}}^{(t)}\to0$,
it follows that
\begin{equation}
\lim_{t\to\infty}
\left\|
\boldsymbol{\hat f}
\left(\hat{\boldsymbol u}^{(t)}\right)
\right\|_{\mathcal Y}=0.
\end{equation}

By the residual-to-solution stability
in Definition~\ref{assu:260905-01},
the reconstruction error of each
PGME-AWL-generated physical field
is bounded by
\begin{equation}
\left\|
\hat{\boldsymbol u}^{(t)}
-\boldsymbol u
\right\|_{\mathcal X}
\leq
C_{\mathrm{st}}
\left\|
\boldsymbol{\hat f}
\left(\hat{\boldsymbol u}^{(t)}\right)
\right\|_{\mathcal Y}.
\label{eq:260910-44}
\end{equation}
Combining \eqref{eq:260910-42}
and \eqref{eq:260910-44} yields
\begin{equation}
\left\|
\hat{\boldsymbol u}^{(t)}
-\boldsymbol u
\right\|_{\mathcal X}
\leq
C_{\mathrm{st}}
\sqrt{
\frac{C_{\mathrm{sam}}}{\underline w}
\mathcal L^{(t)}
\left(\boldsymbol\Theta^{(t)}\right)
+
\varepsilon_{\mathrm{sam}}^{(t)}
}.
\label{eq:260910-45}
\end{equation}

Thus, the convergence of the
PGME-AWL objective and the vanishing
sampling error imply
\begin{equation}
\lim_{t\to\infty}
\left\|
\hat{\boldsymbol u}^{(t)}
-\boldsymbol u
\right\|_{\mathcal X}=0,
\end{equation}
which completes the proof.
\end{proof}

\begin{theorem}[Conditional Convergence of Physical-Field Reconstruction]
\label{theorem:260910-03}
Under Definition~\ref{assu:260905-01},
suppose that the conditions of
Theorem~\ref{theorem:260910-02}
and Assumptions~\ref{assum:260910-03}
and~\ref{assum:261106-01} hold.
If the local gradient-dominance condition
holds with $\mathcal L_{s,\min}=0$
for all $s\in\mathcal S$, then the
physical fields reconstructed by PGME-AWL
satisfy
\begin{equation}
\lim_{t\to\infty}
\left\|
\hat{\boldsymbol u}^{(t)}
-\boldsymbol u
\right\|_{\mathcal X}=0.
\label{eq:260910-33}
\end{equation}
\end{theorem}

\begin{proof}
PGME-AWL generates coupled sequences
of adaptive weights
$\{\boldsymbol w^{(t)}\}_{t\geq0}$
and network parameters
$\{\boldsymbol\Theta^{(t)}\}_{t\geq0}$
through alternating updates:
\begin{equation}
\begin{aligned}
\boldsymbol w^{(t+1)}
&=
\mathcal U_w
\left(
\boldsymbol w^{(t)},
\boldsymbol\Theta^{(t)}
\right),\\
\boldsymbol\Theta^{(t+1)}
&=
\boldsymbol\Theta^{(t)}
-\eta_\Theta
\nabla_{\boldsymbol\Theta}
\mathcal L^{(t+1)}
\left(\boldsymbol\Theta^{(t)}\right),
\end{aligned}
\end{equation}
where $\mathcal U_w$ denotes the
adaptive-weight update rule.

By Theorem~\ref{theorem:260910-02},
the coupled iterations ensure
\begin{equation}
\lim_{t\to\infty}
\left\|
\nabla\mathcal L_s
\left(\boldsymbol\Theta^{(t)}\right)
\right\|=0,
\qquad \forall s\in\mathcal S.
\end{equation}
Under the local gradient-dominance
condition with
$\mathcal L_{s,\min}=0$,
this implies
\begin{equation}
\lim_{t\to\infty}
\mathcal L_s
\left(\boldsymbol\Theta^{(t)}\right)
=0,
\qquad \forall s\in\mathcal S.
\label{eq:individual_loss_convergence}
\end{equation}

For each iteration $t$, the weighted
objective is given by
\begin{equation}
\mathcal L^{(t)}
\left(\boldsymbol\Theta^{(t)}\right)
=
\sum_{s=1}^{S}
w_s^{(t)}
\mathcal L_s
\left(\boldsymbol\Theta^{(t)}\right).
\end{equation}
Since
$0<\underline w\leq w_s^{(t)}
\leq\overline w$,
we have
\begin{equation}
0\leq
\mathcal L^{(t)}
\left(\boldsymbol\Theta^{(t)}\right)
\leq
\overline w
\sum_{s=1}^{S}
\mathcal L_s
\left(\boldsymbol\Theta^{(t)}\right).
\end{equation}
By \eqref{eq:individual_loss_convergence},
\begin{equation}
\lim_{t\to\infty}
\mathcal L^{(t)}
\left(\boldsymbol\Theta^{(t)}\right)=0.
\end{equation}

Furthermore, the positive lower bound
$w_s^{(t)}\geq\underline w$
implies
\begin{equation}
\sum_{s=1}^{S}
\mathcal L_s
\left(\boldsymbol\Theta^{(t)}\right)
\leq
\frac{1}{\underline w}
\mathcal L^{(t)}
\left(\boldsymbol\Theta^{(t)}\right).
\end{equation}
By Assumption~\ref{assum:261106-01},
\begin{equation}
\left\|
f\left(\hat{\boldsymbol u}^{(t)}\right)
\right\|_{\mathcal Y}
\leq
\sqrt{
\frac{C_{\mathrm{sam}}}{\underline w}
\mathcal L^{(t)}
\left(\boldsymbol\Theta^{(t)}\right)
+
\varepsilon_{\mathrm{sam}}^{(t)}
}.
\label{eq:260910-42}
\end{equation}
Since
$\mathcal L^{(t)}
(\boldsymbol\Theta^{(t)})\to0$
and
$\varepsilon_{\mathrm{sam}}^{(t)}\to0$,
we obtain
\begin{equation}
\lim_{t\to\infty}
\left\|
\boldsymbol{\hat f}\left(\hat{\boldsymbol u}^{(t)}\right)
\right\|_{\mathcal Y}=0.
\end{equation}

Moreover, by Definition~\ref{assu:260905-01}
\begin{equation}
\left\|
\hat{\boldsymbol u}^{(t)}
-\boldsymbol u
\right\|_{\mathcal X}
\leq
C_{\mathrm{st}}
\left\|
\boldsymbol{\hat f}\left(\hat{\boldsymbol u}^{(t)}\right)
\right\|_{\mathcal Y}.
\label{eq:260910-44}
\end{equation}
Combining \eqref{eq:260910-42}
and \eqref{eq:260910-44} yields
\begin{equation}
\left\|
\hat{\boldsymbol u}^{(t)}
-\boldsymbol u
\right\|_{\mathcal X}
\leq
C_{\mathrm{st}}
\sqrt{
\frac{C_{\mathrm{sam}}}{\underline w}
\mathcal L^{(t)}
\left(\boldsymbol\Theta^{(t)}\right)
+
\varepsilon_{\mathrm{sam}}^{(t)}
}.
\label{eq:260910-45}
\end{equation}
Taking $t\to\infty$ gives
\begin{equation}
\lim_{t\to\infty}
\left\|
\hat{\boldsymbol u}^{(t)}
-\boldsymbol u
\right\|_{\mathcal X}=0,
\end{equation}
which completes the proof.
\end{proof}}
\begin{theorem}[Conditional Guarantee of Physical-Field Reconstruction]
\label{theorem:260910-03}
Under Definition~\ref{assu:260905-01},
suppose that the conditions of
Theorem~\ref{theorem:260910-02}
and Assumptions~\ref{assum:260910-03}
and~\ref{assum:261106-01} hold.
For the adaptive weights
$\left\{w_s^{(t)}\right\}_{t\geq0}$
and network parameters
$\left\{\boldsymbol\Theta^{(t)}\right\}_{t\geq0}$
generated by PGME-AWL,
for any $\varepsilon>0$,
there exist $\delta>0$ and $T\in\mathbb N$
such that, for all $t\geq T$,
\begin{equation}
\mathcal L^{(t)}(\boldsymbol\Theta^{(t)})
<\delta
\quad\Longrightarrow\quad
\left\|
\hat{\boldsymbol u}^{(t)}
-\boldsymbol u
\right\|_{\mathcal X}
<\varepsilon.
\label{eq:260910-33}
\end{equation}
\end{theorem}

\begin{proof}
Let $\mathcal U_{\text{MEAW}}$ denote the adaptive weight mechanism of Algorithm
\ref{alg:MEAW}.
Thus, PGME-AWL generates coupled sequences of
adaptive weights and network parameters
through alternating updates:
\begin{equation}
\begin{aligned}
\boldsymbol w^{(t+1)}
&=
\mathcal U_w
\left(
\boldsymbol w^{(t)};
\left\{\mathcal L_s(\boldsymbol\Theta^{(t)})\right\}_{s=1}^{S}
\right),\\
\boldsymbol\Theta^{(t+1)}
&=
\underset{\boldsymbol\Theta}{\arg\min}\,
\mathcal L^{(t+1)}(\boldsymbol\Theta)=
\underset{\boldsymbol\Theta}{\arg\min}\,
\sum_{s=1}^{S}
w_s^{(t+1)}
\mathcal L_s(\boldsymbol\Theta).
\end{aligned}
\end{equation}
For each iteration $t$, the weighted
objective is given by
\begin{equation}
\mathcal L^{(t)}(\boldsymbol\Theta^{(t)})
=
\sum_{s=1}^{S}
w_s^{(t)}
\mathcal L_s(\boldsymbol\Theta^{(t)}).
\end{equation}
Since $w_s^{(t)}\geq\underline w>0$,
we have
\begin{equation}
\sum_{s=1}^{S}
\mathcal L_s(\boldsymbol\Theta^{(t)})
\leq
\frac{1}{\underline w}
\mathcal L^{(t)}(\boldsymbol\Theta^{(t)}).
\end{equation}
By Assumption~\ref{assum:261106-01},
\begin{equation}
\left\|
f(\hat{\boldsymbol u}^{(t)})
\right\|_{\mathcal Y}
\leq
\sqrt{
\frac{C_{\mathrm{sam}}}{\underline w}
\mathcal L^{(t)}(\boldsymbol\Theta^{(t)})
+
\varepsilon_{\mathrm{sam}}^{(t)}
}.
\label{eq:260910-42}
\end{equation}

Furthermore, the stability condition in
Assumption~\ref{assum:260910-03}
gives
\begin{equation}
\left\|
\hat{\boldsymbol u}^{(t)}
-\boldsymbol u
\right\|_{\mathcal X}
\leq
C_{\mathrm{st}}
\left\|
f(\hat{\boldsymbol u}^{(t)})
\right\|_{\mathcal Y},
\label{eq:260910-44}
\end{equation}
where $f(\boldsymbol u)=0$.
Combining \eqref{eq:260910-42}
and \eqref{eq:260910-44} yields
\begin{equation}
\left\|
\hat{\boldsymbol u}^{(t)}
-\boldsymbol u
\right\|_{\mathcal X}
\leq
C_{\mathrm{st}}
\sqrt{
\frac{C_{\mathrm{sam}}}{\underline w}
\mathcal L^{(t)}(\boldsymbol\Theta^{(t)})
+
\varepsilon_{\mathrm{sam}}^{(t)}
}.
\label{eq:260910-45}
\end{equation}

For any $\varepsilon>0$, choose
\begin{equation}
\delta=
\frac{\underline w\varepsilon^2}
{2C_{\mathrm{st}}^2C_{\mathrm{sam}}}.
\end{equation}
Since $\varepsilon_{\mathrm{sam}}^{(t)}\to0$,
there exists $T\in\mathbb N$ such that
\begin{equation}
\varepsilon_{\mathrm{sam}}^{(t)}
<
\frac{\varepsilon^2}
{2C_{\mathrm{st}}^2},
\qquad \forall t\geq T.
\end{equation}
Thus, for all $t\geq T$,
whenever
$\mathcal L^{(t)}(\boldsymbol\Theta^{(t)})
<\delta$,
\begin{equation}
\begin{aligned}
\left\|
\hat{\boldsymbol u}^{(t)}
-\boldsymbol u
\right\|_{\mathcal X}
&<
C_{\mathrm{st}}
\sqrt{
\frac{C_{\mathrm{sam}}}{\underline w}
\delta
+
\frac{\varepsilon^2}
{2C_{\mathrm{st}}^2}
}\\
&=\varepsilon.
\end{aligned}
\label{eq:260910-47}
\end{equation}
Therefore, \eqref{eq:260910-33} holds
for the coupled adaptive-weight and
network-parameter iterates generated
by PGME-AWL.
\end{proof}

\begin{theorem}[Conditional Convergence of Physical-Field Reconstruction]
\label{theorem:260910-03}
Under Definition~\ref{assu:260905-01},
suppose Theorem~\ref{theorem:260910-02}, Assumptions~\ref{assum:260910-03}, 
and~\ref{assum:261106-01} hold.
If $\left\{\boldsymbol\Theta^{(t)}\right\}_{t\geq0}$ satisfy
$ \displaystyle 
\lim_{t\to\infty}
\mathcal L_s
\left(\boldsymbol\Theta^{(t)}\right)
=0,
\ 
\forall s\in\mathcal S,
$ then, for any $\varepsilon>0$,
there exist $\delta>0$ and $T\in\mathbb N$
such that, for all $t\geq T$,
\begin{equation}
\mathcal L^{(t)}\left(\boldsymbol\Theta^{(t)}\right)<\delta
\quad\Longrightarrow\quad
\left\|
\hat{\boldsymbol u}^{(t)}
-
\boldsymbol u
\right\|_{\mathcal X}
<
\varepsilon,
\label{eq:260910-33}
\end{equation}
\end{theorem}
\begin{proof}
By \eqref{eq:260920-01},
\begin{equation}
\begin{aligned}
\left\|\boldsymbol{\hat f}\left(\hat{\boldsymbol{u}}^{(t)}\right)\right\|_{\mathcal{Y}}^2= & \sum_{q=1}^Q\left(\left\|\boldsymbol{\hat f}_{D, q}\left(\hat{\boldsymbol{u}}^{(t)}\right)\right\|_{\mathcal{Y}_{D, q}}^2+\left\|\boldsymbol{\hat f}_{P, q}\left(\hat{\boldsymbol{u}}^{(t)}\right)\right\|_{\mathcal{Y}_{P, q}}^2\right) \\
& +\sum_{\substack{1\leq q<j\leq Q\\
\Gamma_{qj}\neq\emptyset}}\left\|\boldsymbol{\hat f}_{I, q j}\left(\hat{\boldsymbol{u}}^{(t)}\right)\right\|_{\mathcal{Y}_{I, qj}}^2 
\end{aligned}
\end{equation}
is achieved with $\hat{\boldsymbol u}\left(\cdot;\boldsymbol\Theta^{(t)}\right)$.
\if false
Then, $\displaystyle  \mathcal L^{(t)}
=
\sum_{s=1}^{S}
w_s^{(t)}
\left\|
\boldsymbol {\hat f}_s
\left(
\hat{\boldsymbol u}^{(t)}
\right)
\right\|_{\mathcal Y_s}^{2}$ achieves based on 
\eqref{eq:260825-09}, where $\displaystyle  \mathcal L^{(t)}$ denote as $\mathcal L^{(t)}\left(\boldsymbol\Theta^{(t)}\right)$.
Therefore,
 $\displaystyle
\mathcal L^{(t)}
\hspace{-1mm}=\hspace{-1mm}
\sum_{s=1}^{S}
w_s^{(t)}
\left\|
\boldsymbol {\hat f}_s
\left(
\hat{\boldsymbol u}^{(t)}
\right)
\right\|_{\mathcal Y_s}^{2}
\hspace{-1mm}\geq\hspace{-1mm}
\underline w
\sum_{s=1}^{S}
\left\|
\boldsymbol {\hat f}_s
\left(
\hat{\boldsymbol u}^{(t)}
\right)
\right\|_{\mathcal Y_s}^{2}
\hspace{-1mm}=\hspace{-1mm}
\underline w
\left\|
\boldsymbol {\hat f}
\left(
\hat{\boldsymbol u}^{(t)}
\right)
\right\|_{\mathcal Y}^{2}.
$\fi
Since
$\mathcal L^{(t)} =\sum_{s=1}^{S}
w_s^{(t)}
\mathcal L_s(\boldsymbol\Theta^{(t)})$
and $w_s^{(t)}\geq\underline w>0$,
we have
$
\mathcal L^{(t)}
\geq
\underline w
\sum_{s=1}^{S}
\mathcal L_s\left(\boldsymbol\Theta^{(t)}\right).
$
Hence,
\begin{equation}
\left\|
\boldsymbol{\hat f}
\left(\hat{\boldsymbol u}^{(t)}\right)
\right\|_{\mathcal Y}
\leq
\sqrt{
\frac{C_{\mathrm{sam}}}{\underline w}
\mathcal L^{(t)}
+
\varepsilon_{\mathrm{sam}}^{(t)}
},
\label{eq:260910-42}
\end{equation}
can be achieved according to Assumption~\ref{assum:261106-01}.
\if false
Hence,
\begin{equation}
\left\|
\boldsymbol {\hat f}
\left(
\hat{\boldsymbol u}^{(t)}
\right)
\right\|_{\mathcal Y}
\leq
\frac{1}{\sqrt{\underline w}}
\sqrt{\mathcal L^{(t)}}.
\label{eq:260910-42}
\end{equation}
\fi Accordingly,
there exists a constant $C_{\rm st}>0$ such that
\begin{equation}
\hspace{-2mm}
\begin{aligned}
\left\|
\hat{\boldsymbol u}^{(t)}
-
\boldsymbol u
\right\|_{\mathcal X}
 \hspace{-1mm}\leq\hspace{-1mm}
C_{\rm st}
\left\|
\boldsymbol {\hat f}
\left(
\hat{\boldsymbol u}^{(t)}
\right)
-
\boldsymbol { f}(\boldsymbol u)
\right\|_{\mathcal Y}
\hspace{-2mm}=\hspace{-1mm}
C_{\rm st}
\left\|
\boldsymbol{\hat f}
\left(
\hat{\boldsymbol u}^{(t)}
\right)
\right\|_{\mathcal Y}.
\label{eq:260910-44}
\end{aligned}
\end{equation}
Combining \eqref{eq:260910-42} and \eqref{eq:260910-44} gives

\begin{equation}
\left\|
\hat{\boldsymbol u}^{(t)}
-\boldsymbol u
\right\|_{\mathcal X}
\leq
C_{\rm st}
\sqrt{
\frac{C_{\mathrm{sam}}}{\underline w}
\mathcal L^{(t)}
+
\varepsilon_{\mathrm{sam}}^{(t)}
}.
\label{eq:260910-45}
\end{equation}

\if falseFor any $\varepsilon>0$, choose
$\displaystyle
\delta
=
\frac{\underline w}{C_{\rm st}^{2}}
\varepsilon^{2}.
$
Then, whenever $\mathcal L^{(t)}<\delta$,
\begin{equation}\notag
\left\|
\hat{\boldsymbol u}^{(t)}
-
\boldsymbol u
\right\|_{\mathcal X}
<
\frac{C_{\rm st}}{\sqrt{\underline w}}
\sqrt{\delta}
=
\varepsilon.
\label{eq:260910-47}
\end{equation}\fi
For any $\varepsilon>0$, choose
$
\delta
=
\frac{\underline w\varepsilon^{2}}
{2C_{\rm st}^{2}C_{\mathrm{sam}}}.
$
Since $\varepsilon_{\mathrm{sam}}^{(t)}\to0$,
there exists $T\in\mathbb N$ such that
$
\varepsilon_{\mathrm{sam}}^{(t)}
<
\frac{\varepsilon^{2}}{2C_{\rm st}^{2}},
\  \forall t\geq T.
$
Then, for all $t\geq T$, whenever
$\mathcal L^{(t)}<\delta$,
\begin{equation}
\begin{aligned}
\left\|
\hat{\boldsymbol u}^{(t)}
-\boldsymbol u
\right\|_{\mathcal X}
<
C_{\rm st}
\sqrt{
\frac{C_{\mathrm{sam}}}{\underline w}
\delta
+
\frac{\varepsilon^{2}}{2C_{\rm st}^{2}}
}
=\varepsilon.
\end{aligned}
\label{eq:260910-47}
\end{equation}
\if false
This proves \eqref{eq:260910-33}.
Moreover, \eqref{eq:260915-01} together with the bounded adaptive weights implies
$\mathcal L^{(t)}\rightarrow0$ as $t\rightarrow\infty$.
Therefore, taking the limit in \eqref{eq:260910-45} yields
\begin{equation}
\lim_{t\rightarrow\infty}
\left\|
\hat{\boldsymbol u}^{(t)}
-
\boldsymbol u
\right\|_{\mathcal X}
=
0,
\end{equation}
which verifies the heterogeneous field reconstruction by using the proposed PGME-AWL.
\fi
\end{proof}
In summary, PGME-AWL coordinates the sufficient descent of the
weighted composite objective with the convergence of the individual
loss components. Specifically, the composite objective satisfies
\[
\mathcal L^{(t)}
\left(\boldsymbol\Theta^{(t+1)}\right)
\leq
\mathcal L^{(t)}
\left(\boldsymbol\Theta^{(t)}\right)
-
\frac{\eta_{\Theta}}{2}
\left\|
\nabla\mathcal L^{(t)}
\left(\boldsymbol\Theta^{(t)}\right)
\right\|^2,
\]
while, under the local gradient-dominance condition with
$\mathcal L_{s,\min}=0$, the individual loss components satisfy
\[
\lim_{t\to\infty}
\left\|
\nabla\mathcal L_s
\left(\boldsymbol\Theta^{(t)}\right)
\right\|
=0
\quad\Longrightarrow\quad
\lim_{t\to\infty}
\mathcal L_s
\left(\boldsymbol\Theta^{(t)}\right)
=0,
\qquad
\forall s\in\mathcal S.
\]
Consequently, the vanishing heterogeneous residual, together with the
Lipschitz stability of the governing system, yields
\[
\left\|
\boldsymbol {\hat f}
\left(\hat{\boldsymbol u}^{(t)}\right)
\right\|_{\mathcal Y}
\to0
\quad\Longrightarrow\quad
\left\|
\hat{\boldsymbol u}^{(t)}
-
\boldsymbol u
\right\|_{\mathcal X}
\to0.
\]\fi
\section{Illustrate Example}\label{sec:260825-03}
We evaluate PGME-AWL on three representative heterogeneous
PDE systems: heat, Maxwell's, and N-S equations.
Each subdomain employs a fully connected neural network
(FCNN) with Xavier initialization and Tanh activations.
To capture high-frequency features, random Fourier features
(RFFs) are incorporated into the input layer through
$\boldsymbol B\in\mathbb R^{n_f\times n_v}$,
with rows independently sampled from
$\mathcal N(\boldsymbol 0,\sigma^2\boldsymbol I)$,
where $n_f$ and $n_v$ denote the number of Fourier
frequencies and input dimensions, respectively. 
The subdomain parameters $\boldsymbol\Theta_q$,
$q\in\mathcal Q$, are optimized using Adam
followed by L-BFGS for coarse training and fine-tuning.

All experiments are implemented in PyTorch 2.0.0
and conducted on a workstation with 60 GB RAM
and an NVIDIA GeForce RTX 4090D GPU.
The reconstruction accuracy of PGME-AWL is evaluated
using the root mean squared error (RMSE) $\displaystyle
=
\sqrt{
\frac{1}{|\mathcal T_e|}
\sum_{(\boldsymbol x,t,\boldsymbol u)\in\mathcal T_e}
\left\|\hat{\boldsymbol u}(\boldsymbol x,t)
-\boldsymbol u(\boldsymbol x,t)\right\|_2^2
},
$
relative $L_2$ error $\displaystyle
(\mathcal E_{L_2})
=
\frac{\left\|\boldsymbol u-\hat{\boldsymbol u}\right\|_2}
{\left\|\boldsymbol u\right\|_2},
$ and coefficient of determination ($R^2$)
$\displaystyle
=
1-
\frac{\|\boldsymbol u-\hat{\boldsymbol u}\|_2^2}
{\|\boldsymbol u-\bar{\boldsymbol u}\|_2^2}.
$
Here, $\mathcal T_e$ is the test dataset,
$\hat{\boldsymbol u}$ and $\boldsymbol u$ denote
the predictions and ground truth, respectively,
and $\bar{\boldsymbol u}$ is the mean ground-truth value.
\subsection{Heat Equation}\label{sec:260923-01}
A coupled system of heat equations with heterogeneous physical properties serves as a candidate mathematical tool for describing complex spatiotemporal dynamics in industrial applications, such as two-phase Stefan problems \cite{cai2021physics}
and porous-media thermal management.
To evaluate PGME-AWL, we consider the following
heat equations to generate training data:
\begin{equation}\label{eq:260822}
\frac{\partial {u}_i}{\partial t}
-\alpha_i\frac{\partial^2 u_i}{\partial x^2}
+\eta_i u_i
=
g_i(x,t),\quad x\in\Omega_i,   t\in[0,T],  i=1,2 
\end{equation}
where $x\in[0,1]$ and $t\in[0,1]$, $u_i(x,t)$  denotes
the unknown temperature field in subdomain $\Omega_i$, $\alpha_i$ is
the thermal diffusivity, $\eta_i$ is the reaction coefficient, and
$g_i(x,t)$ is the  corresponding source.
The moving interface is located at
$x=s(t)$, which divides $\Omega$ into
$\Omega_1=\{x<s(t)\}$ and $\Omega_2=\{x>s(t)\}$. To present heterogeneous media,
$\alpha_{i}$ and $\eta_{i}$ are assumed to be piecewise constants. 
Energy conservation across heterogeneous interfaces requires
\begin{equation}\label{eq:260824}
u_1(s(t),t) = u_2(s(t),t), \quad
\alpha_1\frac{\partial u_1}{\partial x}(s(t),t)
= \alpha_2\frac{\partial u_2}{\partial x}(s(t),t).
\end{equation}
Here, the acquisition of training and testing datasets is obtained according to  \cite{courant1962methods}
in this paper.
\if false
The analytical solutions are as follows:
\begin{subequations}\label{eq:260824-01}
\begin{align}
&u_1(x,t) = \sin(\pi x)\,e^{-\beta t}, \\
&u_2(x,t) = \sin(\pi x)\,e^{-\beta t}
\left[1+\gamma\bigl(s(t)\bigr)\bigl(x-s(t)\bigr)\right], \\
&s(t) = 0.5+0.25\sin(2\pi t).
\end{align}
\end{subequations}
Here, $\beta$ is the decay rate, $\gamma(s)$ is
an auxiliary coefficient associated with the moving interface, and
$\kappa$ is a dimensionless
constant determined by the diffusivity contrast.
The corresponding source terms are
$$
\begin{aligned}
g_1(x,t)&=u_1(x,t)\left(-\beta+\alpha_1\pi^2+\eta_1\right),\\
g_2(x,t)&=\frac{\partial u_2}{\partial t}
-\alpha_2\frac{\partial^2 u_2}{\partial x^2}
+\eta_2 u_2.
\end{aligned}
$$
To generate the training and testing datasets, we set
$\alpha_1=0.01$ and $\eta_1=10^{-4}$ in $\Omega_1$, while
$\alpha_2=1.0$ and $\eta_2=1.0$ in $\Omega_2$.
Then, we set $\beta=0.3$, $\gamma(s)=\kappa/\tan(\pi s)$, and
$\kappa=\left(\alpha_1/\alpha_2-1\right)\pi$.
\fi

In this case, two  FCNNs, $Net_1$ and $Net_2$, each comprise
four hidden layers with 128 neurons per layer and an RFF
mapping $\boldsymbol B\in\mathbb R^{30\times 2}$
with $\sigma=2.0$.
The subdomain parameters $\boldsymbol\Theta_q$ ($q=1,2$)
are optimized using Adam for 20,000 iterations
(cosine-annealed learning rate: $10^{-3}$ to $10^{-5}$;
gradient clipping: 1.0), followed by L-BFGS for
5,000 steps (learning rate: 0.5; history size: 50;
maximum inner iterations: 20; strong Wolfe line search).
MEAW uses $\eta_w=0.06$,
$(\beta_1,\beta_2)=(0.9,0.999)$, and
$(w_{\min},w_{\max})=(0.01,100)$.
For training, $N_a=2100$ data points are sampled,
including 2000 initial-condition (IC) and 50 points per
boundary condition (BC).
Additionally, $N_1=12000$ and $N_2=15000$
collocation points are randomly sampled in $\Omega_1$ and
$\Omega_2$, respectively, to enforce \eqref{eq:260822},
along with $N_I=3000$ interface points to enforce
\eqref{eq:260824}.

Fig. \ref{fig:260824-01}(a) presents the absolute error $\lvert u-\hat{u}\rvert$ of the temperature field reconstructed by PGME-AWL. 
\begin{figure}[h]
\begin{center}
\includegraphics[width=8cm]{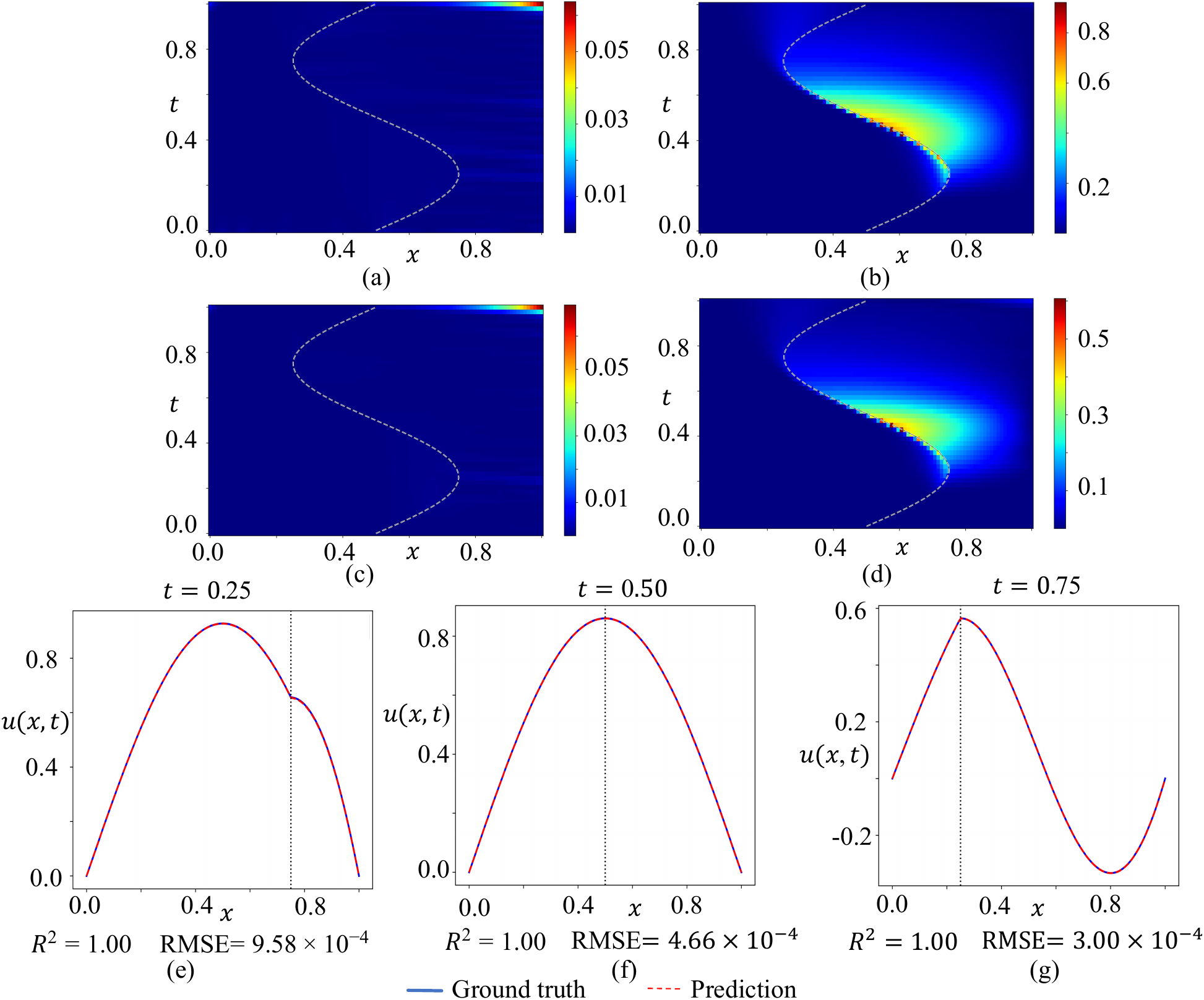}
\caption{Reconstruction results for the heat equation
\eqref{eq:260822}.
(a)--(d) Absolute errors of PGME-AWL, FIX-PINN,
ConFIG, and LIC, respectively.
(e)--(g) Predictions and ground-truths snapshots at
$t=0.25$, $0.50$, and $0.75$, respectively.}
\label{fig:260824-01}
\end{center}
\end{figure}
Figs. \ref{fig:260824-01}(b)–(d) illustrate the corresponding absolute errors of the recent state-of-the-art (SOTA) methods listed in Table \ref{tab:260822}, which serve as benchmarks for evaluating the proposed method.
Note that the predominant errors near the heterogeneous interface observed for the SOTA methods in Figs.\ref{fig:260824-01}(b) and (d) highlight the remaining challenges in interface reconstruction and motivate further research in related areas.
The performances with respect to fixed time $t=0.25$, $t=0.5$, and $t=0.75$ of PGME-AWL are shown in Figs.\ref{fig:260824-01}(e)-(g).
\begin{table}[h]
\begin{center}\vspace{-1mm}
\caption{{Benchmark tests}}
\vspace{-2mm}
\label{tab:260822} 
\setlength{\tabcolsep}{3mm}{
\begin{tabular}{ccc}
\hline
Item&
\tabincell{c}{Method}&
\tabincell{c}{Core Framework}
\\\hline
1&FIX‑PINN \cite{raissi2019physics}& \tabincell{c}{predetermined}
\\\hline
2&ConFIG\cite{barreau2025control} & \tabincell{c}{gradient-direction}
\\\hline
3&\tabincell{c}{LIC}\cite{liu2025config} & \tabincell{c}{feedback-based}
\\\hline
\end{tabular}}
\end{center}
\end{table}
For a fair comparison, all hyperparameter settings are kept identical across the baseline models, including the numbers of sampling points
$N_i$ ($i\in\{1,2,I\}$), network architecture, and other training
configurations.
Table~\ref{tab:heat_result} compares the physical-field reconstruction performance of PGME-AWL with SOTA baseline methods, highlighting the effectiveness of adaptive loss weighting in heterogeneous media.
\begin{table}[h]
\centering
\caption{Physical-field reconstruction performance of PGME-AWL and baseline methods for the heat equation in heterogeneous media}
\label{tab:heat_result}
\setlength{\tabcolsep}{3pt}
\sisetup{detect-weight=true}
\begin{tabular}{cc*{2}{S}}
\hline
Method & Criteria & \multicolumn{2}{c}{$u$} \\
\cline{3-4}
& & {$\Omega_1$} & {$\Omega_2$} \\
\hline

\multirow{3}{*}{\tabincell{c}{PGME-\\AWL}}
& $\mathcal{E}_{\mathcal{L}_2}$ & 6.5416e-04 & \bfseries 8.0850e-03 \\
& RMSE                         & 4.1502e-04 &  \bfseries 3.8794e-03 \\
& $R^2$                        & \bfseries 1.0000e+00 & \bfseries 9.9986e-01 \\
\hline

\multirow{3}{*}{FIX-PINN}
& $\mathcal{E}_{\mathcal{L}_2}$ & 9.9454e-02 & 3.9248e-01 \\
& RMSE                         & 6.3097e-02 & 1.8832e-01 \\
& $R^2$                        & 9.5342e-01 & 6.7212e-01 \\
\hline

\multirow{3}{*}{ConFIG}
& $\mathcal{E}_{\mathcal{L}_2}$ & \bfseries 4.0701e-04 & 8.4967e-03 \\
& RMSE                         & \bfseries 2.5822e-04 & 4.0769e-03 \\
& $R^2$                        & \bfseries1.0000e+00 &  9.9985e-01 \\
\hline

\multirow{3}{*}{\tabincell{c}{LIC}}
& $\mathcal{E}_{\mathcal{L}_2}$ & 5.5003e-02 & 2.1020e-01 \\
& RMSE                         & 3.4896e-02 & 1.0086e-01 \\
& $R^2$                        &  9.8575e-01 & 9.0596e-01 \\
\hline

\end{tabular}

\par\vspace{0.3em}
\parbox{\linewidth}{\footnotesize
Note: Best values are shown in bold.}
\end{table}
However, although FIX-PINN uses its best-performing weights selected
through trial-and-error tuning, these fixed weights cannot
adapt to evolving optimization states.
LIC improves reconstruction
accuracy through feedback-based weight adaptation, but its leakage mechanism may introduce a trade-off
between accuracy and robustness, potentially causing
steady-state bias. 
Note that PGME-AWL and ConFIG achieve comparable accuracy, with marginal advantages in different subdomains. ConFIG mitigates gradient conflicts, while PGME-AWL regulates the relative convergence of individual objectives. Given the moderate heterogeneity among the loss objectives in this case, both mechanisms yield comparable reconstruction accuracy.
Fig.~\ref{fig:260923-heatcurve} further compares
the convergence of individual loss terms.
\begin{figure}[h]
\begin{center}
\includegraphics[width=7cm]{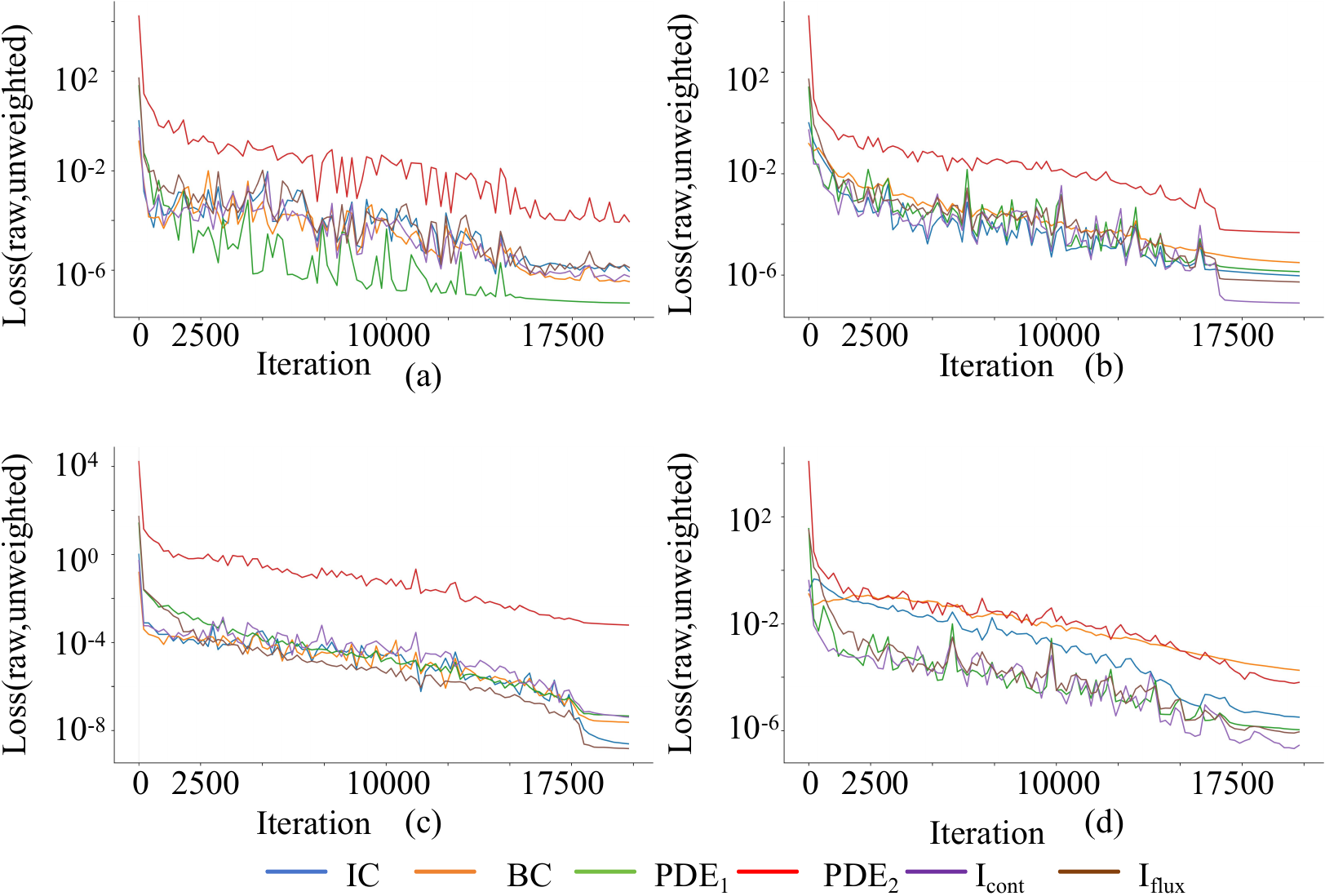}
\caption{Convergence curves of individual loss terms for the heat equation. 
(a) PGME-AWL. 
(b) FIX-PINN. 
(c) ConFIG. 
(d) LIC.
}
\label{fig:260923-heatcurve}
\end{center}
\end{figure}
FIX-PINN reduces all losses but lacks adaptive
coordination shown in Fig. \ref{fig:260923-heatcurve} (b), whereas LIC
improves loss balancing shown in Fig. \ref{fig:260923-heatcurve} (d) through feedback adaptation
without explicitly resolving gradient conflicts.
ConFIG promotes smooth and consistent descent
by mitigating gradient conflicts, as shown in shown in Fig. \ref{fig:260923-heatcurve} (c).
PGME-AWL dynamically adjusts the loss weights in Fig. \ref{fig:260923-heatcurve} (a),
exhibiting intermediate fluctuations followed by coordinated convergence.
Despite their distinct optimization strategies, ConFIG and PGME-AWL achieve comparable reconstruction accuracy through gradient-direction and relative-convergence coordination, respectively, as reported in Table~\ref{tab:heat_result}.
\if false
\begin{figure}[h]
\begin{center}
\includegraphics[width=10cm]{TEST.pdf}
\caption{Absolute reconstruction errors for the heat equation. 
(a)FIX-PINN.
(b)ConFIG.
(c)LIC.
}
\label{fig:260922-01}
\end{center}
\end{figure}
\fi
\subsection{Maxwell's equations}
We further evaluate PGME-AWL using Maxwell's equations
in heterogeneous media, which govern electromagnetic
phenomena in applications such as aero-engine sensing
and monitoring \cite{piao2024domain}.
The governing 2-D transverse magnetic (TM) equations are
\begin{equation}\label{eq:261115-01}
\begin{aligned}
&\mu_k\frac{\partial H_x}{\partial t}
+\frac{\partial E_z}{\partial y}=0,\notag\\
&\mu_k\frac{\partial H_y}{\partial t}
-\frac{\partial E_z}{\partial x}=0,\notag\\
&\varepsilon_k\frac{\partial E_z}{\partial t}
+\sigma_k E_z
-\left(\frac{\partial H_y}{\partial x}
-\frac{\partial H_x}{\partial y}\right)=S_k,
\end{aligned}
\end{equation}
where $(x,y)\in[-1,1]^2$ and $t\in[0,1]$ denote the spatial coordinates and
time, respectively. In the above, $E_z$ is the $z$-component of the electric
field, and $H_x$ and $H_y$ are the $x$- and $y$-components of the magnetic
field, respectively. 
For each subdomain $\Omega_k$ ($k=1,2$),
$\mu_k$, $\varepsilon_k$, $\sigma_k$, and $S_k$
denote the permeability, permittivity,
conductivity, and source term, respectively.
The circular interface
$\Gamma=\{(x,y):r=0.5\}$, with
$r=\sqrt{x^2+y^2}$, partitions the domain into
$\Omega_1=\{r<0.5\}$ and $\Omega_2=\{r>0.5\}$.
The piecewise-constant material parameters are
$(\varepsilon_1,\mu_1,\sigma_1)=(20,1.5,5)$
and $(\varepsilon_2,\mu_2,\sigma_2)=(2,1,0.05)$.
The interface conditions are 
$ \displaystyle
E_{z,1}\big|_{\Gamma}=E_{z,2}\big|_{\Gamma}
$ and
$\displaystyle H_1\big|_{\Gamma}=\frac{\mu_2}{\mu_1}\,H_2\big|_{\Gamma}
$ 
enforcing tangential electric-field continuity
and the prescribed magnetic-field jump, respectively.
\if false
To generate the training ansd testing dataset, the analytical solutions are as follows:
\begin{align}\notag
E_z&=f(x,y)\cos(2\pi t),\\
H_x&=
\begin{cases}
-\dfrac{1}{2\pi\mu_1}f_y(x,y)\sin(2\pi t), & (x,y)\in\Omega_1,\\[6pt]
-\dfrac{1}{2\pi\mu_2}f_y(x,y)\sin(2\pi t), & (x,y)\in\Omega_2,
\end{cases}\notag\\
H_y&=
\begin{cases}\notag
\dfrac{1}{2\pi\mu_1}f_x(x,y)\sin(2\pi t), & (x,y)\in\Omega_1,\\[6pt]
\dfrac{1}{2\pi\mu_2}f_x(x,y)\sin(2\pi t), & (x,y)\in\Omega_2,
\end{cases}
\end{align}
where
$\displaystyle 
f(x,y)=\cos\left(\frac{\pi x}{4}\right)\cos\left(\frac{\pi y}{4}\right)
+0.3\cos\left(\frac{3\pi x}{4}\right)\cos\left(\frac{5\pi y}{4}\right),
$, $\displaystyle f_x=\partial f/\partial x$, and $f_y=\partial f/\partial y$. 
The source terms are
$\displaystyle
g_1=\left[-40\pi\sin(2\pi t)+5\cos(2\pi t)\right]f-\frac{1}{3\pi}\Delta f\sin(2\pi t)$,
$\displaystyle g_2=\left[-4\pi\sin(2\pi t)+0.05\cos(2\pi t)\right]f-\frac{1}{2\pi}\Delta f\sin(2\pi t)$
with $\Delta f=f_{xx}+f_{yy}$.\fi

In this case, The network architecture and optimization settings follow
Section~\ref{sec:260923-01}, except for the RFF embedding
$\boldsymbol B\in\mathbb R^{30\times3}$ with $\sigma=2.0$, $\eta_w=0.01$
and weight bounds $(w_{\min},w_{\max})=(0.2,100)$.
The training samples comprise
$(N_{\mathrm{IC},1},N_{\mathrm{IC},2})=(2000,3000)$
for ICs, $N_{\mathrm{BC}}=4000$
for BCs,
$(N_{\mathrm{PDE},1},N_{\mathrm{PDE},2})=(6000,8000)$
for PDE residuals, and $N_{\Gamma}=2000$
for interface conditions.

\subsubsection{Comparison study}
Figs.~\ref{fig:260923-01}(a)--(c) illustrate
the spatial distributions of absolute reconstruction
errors for $E_z$ at $t=0$ and for $H_x$ and $H_y$
at $t=0.25$, corresponding to their respective
peak instants.
\begin{figure}[h]
\begin{center}
\includegraphics[width=8cm]{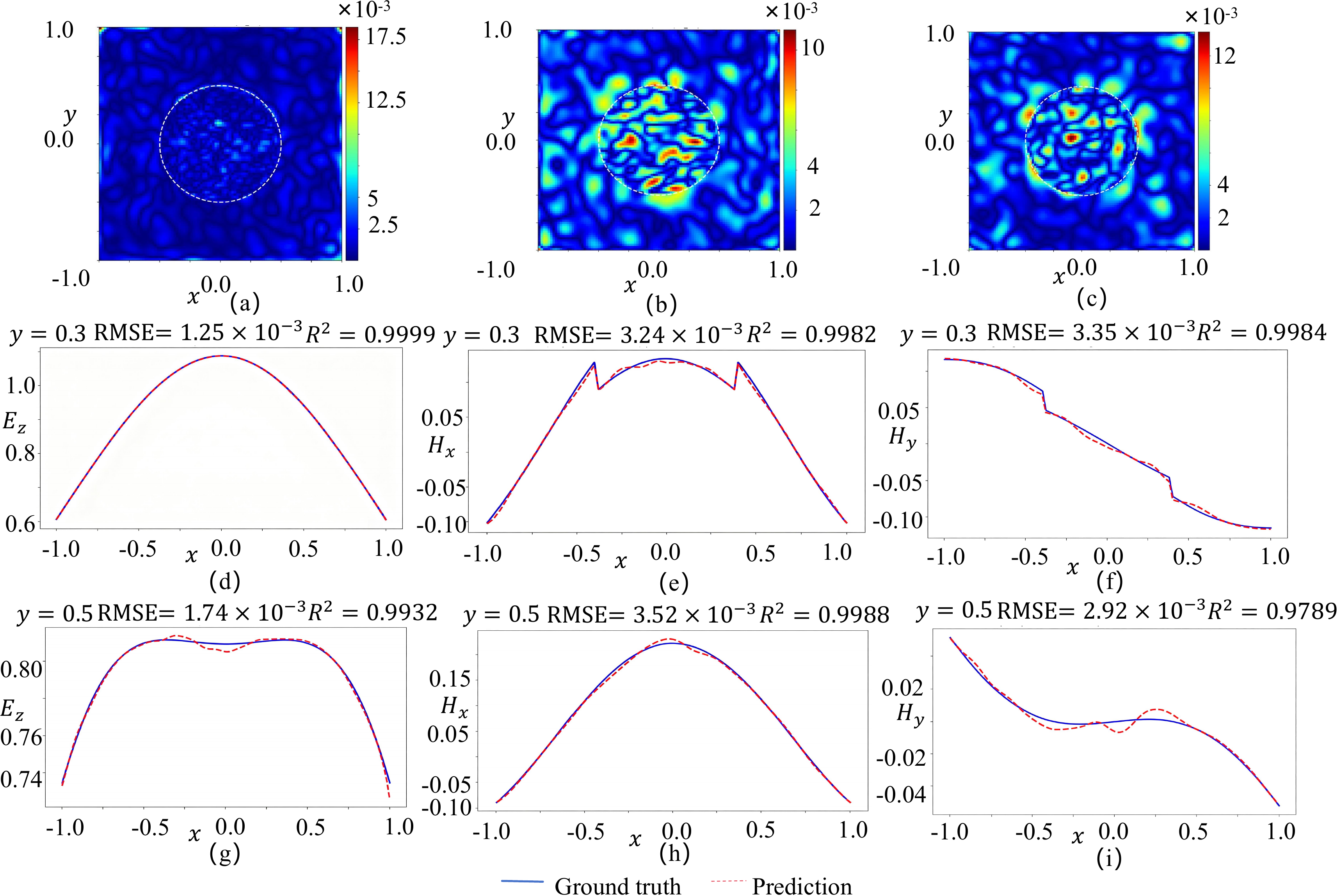}
\caption{Reconstruction results for the heterogeneous-media
2-D TM Maxwell's equations.
(a)--(c) Spatial distributions of absolute reconstruction
errors for $E_z$, $H_x$, and $H_y$, respectively.
(d)--(i) Comparisons of prediction and ground-truth
field snapshots along the $x$-direction at $y=0.3$
and $y=0.5$, respectively.
The snapshots are taken at $t=0$ for $E_z$
and $t=0.25$ for $H_x$ and $H_y$.}
\label{fig:260923-01}
\end{center}
\end{figure}
Furthermore, Figs.~\ref{fig:260923-01}(d)-(i) compare the prediction and exact field snapshots along the $x$-direction at two cross-sections, $y=0.3$ and $y=0.5$.
As described  in Section \ref{sec:260923-01}, the methods listed in Table \ref{tab:260822} are also conducted as benchmarks.
The comparisons
for reconstruction performance are summarized in Table  \ref{tab:260923-max}.
\if false
\begin{table*}[h]
\centering
\caption{Field reconstruction performance for the heterogeneous-media 2-D TM Maxwell's equations benchmark}
\label{tab:260923-max}
\setlength{\tabcolsep}{2.8pt}
\sisetup{detect-weight=true}
\begin{tabular}{cc*{6}{S}}
\hline
Method & Criteria
& \multicolumn{2}{c}{$E_z$}
& \multicolumn{2}{c}{$H_x$}
& \multicolumn{2}{c}{$H_y$} \\
\cline{3-4} \cline{5-6} \cline{7-8}
& & {$E_{z_1}$} & {$E_{z_2}$}
  & {$H_{x_1}$} & {$H_{x_2}$}
  & {$H_{y_1}$} & {$H_{y_2}$} \\
\hline

\multirow{3}{*}{\tabincell{c}{PGME-\\AWL}}
&  $\mathcal{E}_{\mathcal{L}_2}$
& \bfseries 1.3682e-03
& \bfseries 1.8417e-03
& \bfseries 4.0753e-02
& \bfseries 2.6450e-02
& \bfseries 7.4019e-02
& \bfseries 2.7681e-02 \\

& RMSE
& \bfseries 1.5212e-03
& \bfseries 1.3402e-03
& \bfseries 3.8363e-03
& \bfseries 2.2930e-03
& \bfseries 3.3293e-03
& \bfseries 2.1332e-03 \\

& $R^2$
& \bfseries 9.9983e-01
& \bfseries 9.9988e-01
& \bfseries 9.9834e-01
& \bfseries 9.9930e-01
& \bfseries 9.9452e-01
& \bfseries 9.9923e-01 \\
\hline

\multirow{3}{*}{FIX-PINN}
&  $\mathcal{E}_{\mathcal{L}_2}$
& 4.8953e-03 & 6.7224e-03
& 9.4397e-02 & 9.6614e-02
& 1.5238e-01 & 8.1571e-02 \\

& RMSE
& 5.4427e-03 & 4.8919e-03
& 8.8863e-03 & 8.3755e-03
& 6.8537e-03 & 6.2862e-03 \\

& $R^2$
& 9.9777e-01 & 9.9845e-01
& 9.9109e-01 & 9.9067e-01
& 9.7678e-01 & 9.9335e-01 \\
\hline

\multirow{3}{*}{ConFIG}
&  $\mathcal{E}_{\mathcal{L}_2}$
& 4.7578e-03 & 6.1485e-03
& 1.0202e-01 & 1.2266e-01
& 1.6256e-01 & 1.5544e-01 \\

& RMSE
& 5.2898e-03 & 4.4743e-03
& 9.6036e-03 & 1.0633e-02
& 7.3118e-03 & 1.1979e-02 \\

& $R^2$
& 9.9789e-01 & 9.9871e-01
& 9.8959e-01 & 9.8496e-01
& 9.7357e-01 & 9.7584e-01 \\
\hline

\multirow{3}{*}{\tabincell{c}{LIC}}
&  $\mathcal{E}_{\mathcal{L}_2}$
& 4.5975e-02 & 4.7360e-02
& 2.1539e-01 & 4.2674e-01
& 3.1468e-01 & 3.6087e-01 \\
& RMSE
& 5.1116e-02 & 3.4464e-02
& 2.0276e-02 & 3.6994e-02
& 1.4154e-02 & 2.7810e-02 \\
& $R^2$
& 8.0311e-01 & 9.2322e-01
& 9.5361e-01 & 8.1790e-01
& 9.0098e-01 & 8.6977e-01 \\
\hline
\end{tabular}
\par\vspace{0.3em}
\parbox{\linewidth}{\footnotesize
Note: Best values are shown in bold.}
\end{table*}
\fi
Compared with the heat equation \eqref{eq:260822},
the 2-D TM Maxwell's equations \eqref{eq:261115-01}
exhibit greater
heterogeneity among composite optimization objectives. 
Although PGME-AWL and ConFIG achieve comparable performance  case in Section \ref{sec:260923-01}, 
PGME-AWL outperforms ConFIG across all evaluation criteria,
suggesting that gradient-conflict mitigation alone
may be insufficient under stronger heterogeneity,  
as both the direction and scale of optimization require coordination. 
Consequently, 
PGME-AWL benefits from MEAW that accounts for both aspects for reconstruction in this more 
challenging 
setting.
Fig. \ref{fig:260923-Radar} further provides an intuitive comparison of the overall reconstruction performance, 
where PGME-AWL exhibits the best value with respect to the evaluation criteria across the whole domain.
\if false
\begin{figure}[h]
\begin{center}
\includegraphics[width=5cm]{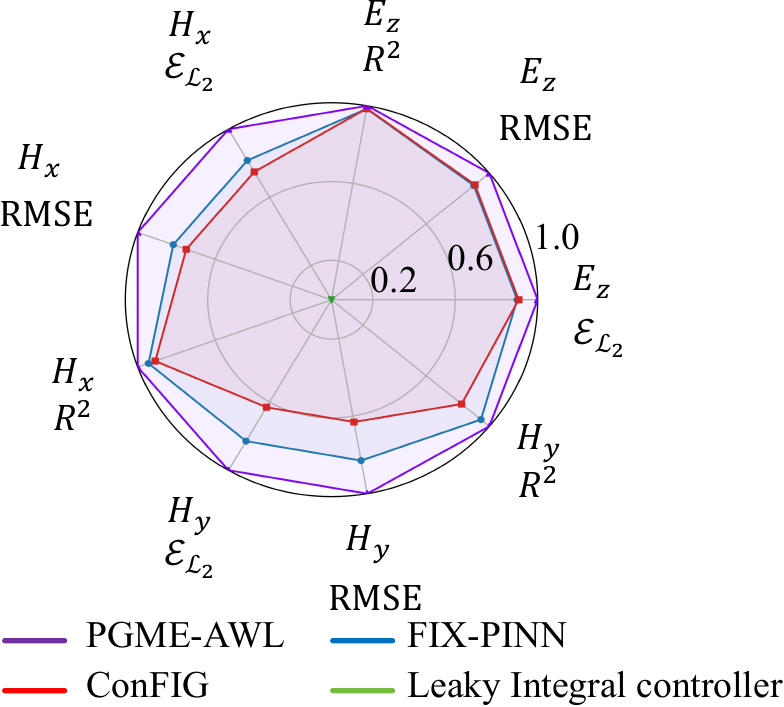}
\caption{Performance-oriented min--max normalized radar chart comparing four methods across $E_z$, $H_x$, and $H_y$ in terms of $L_2$ error, RMSE, and $R^2$.}
\label{fig:260923-Radar}
\end{center}
\end{figure}
\fi
\begin{table*}[hbt!]
\centering

\begin{minipage}[c]{0.76\textwidth}
\centering

\caption{Field reconstruction performance for the
heterogeneous-media 2-D TM Maxwell's equations benchmark}
\label{tab:260923-max}

\setlength{\tabcolsep}{0.8pt}
\sisetup{detect-weight=true}

\resizebox{\linewidth}{!}
{%
\begin{tabular}{cc*{6}{S}}
\hline
Method & Criteria
& \multicolumn{2}{c}{$E_z$}
& \multicolumn{2}{c}{$H_x$}
& \multicolumn{2}{c}{$H_y$} \\
\cline{3-4} \cline{5-6} \cline{7-8}

& & {$E_{z_1}$} & {$E_{z_2}$}
  & {$H_{x_1}$} & {$H_{x_2}$}
  & {$H_{y_1}$} & {$H_{y_2}$} \\
\hline

\multirow{3}{*}{\shortstack{PGME-\\AWL}}
& $\mathcal{E}_{\mathcal{L}_2}$
& \bfseries 1.3682e-03
& \bfseries 1.8417e-03
& \bfseries 4.0753e-02
& \bfseries 2.6450e-02
& \bfseries 7.4019e-02
& \bfseries 2.7681e-02 \\

& RMSE
& \bfseries 1.5212e-03
& \bfseries 1.3402e-03
& \bfseries 3.8363e-03
& \bfseries 2.2930e-03
& \bfseries 3.3293e-03
& \bfseries 2.1332e-03 \\

& $R^2$
& \bfseries 9.9983e-01
& \bfseries 9.9988e-01
& \bfseries 9.9834e-01
& \bfseries 9.9930e-01
& \bfseries 9.9452e-01
& \bfseries 9.9923e-01 \\
\hline

\multirow{3}{*}{FIX-PINN}
& $\mathcal{E}_{\mathcal{L}_2}$
& 4.8953e-03 & 6.7224e-03
& 9.4397e-02 & 9.6614e-02
& 1.5238e-01 & 8.1571e-02 \\

& RMSE
& 5.4427e-03 & 4.8919e-03
& 8.8863e-03 & 8.3755e-03
& 6.8537e-03 & 6.2862e-03 \\

& $R^2$
& 9.9777e-01 & 9.9845e-01
& 9.9109e-01 & 9.9067e-01
& 9.7678e-01 & 9.9335e-01 \\
\hline

\multirow{3}{*}{ConFIG}
&  $\mathcal{E}_{\mathcal{L}_2}$
& 5.0566e-03 & 6.2041e-03
& 1.1644e-01 & 1.2145e-01
& 1.5735e-01 & 1.5286e-01 \\

& RMSE
& 5.6221e-03 & 4.5147e-03
& 1.0961e-02 & 1.0529e-02
& 7.0774e-03 & 1.1780e-02 \\

& $R^2$
& 9.9762e-01 & 9.9868e-01
& 9.8644e-01 & 9.8525e-01
& 9.7524e-01 & 9.7663e-01 \\
\hline

\multirow{3}{*}{\shortstack{LIC}}
& $\mathcal{E}_{\mathcal{L}_2}$
& 4.5975e-02 & 4.7360e-02
& 2.1539e-01 & 4.2674e-01
& 3.1468e-01 & 3.6087e-01 \\

& RMSE
& 5.1116e-02 & 3.4464e-02
& 2.0276e-02 & 3.6994e-02
& 1.4154e-02 & 2.7810e-02 \\

& $R^2$
& 8.0311e-01 & 9.2322e-01
& 9.5361e-01 & 8.1790e-01
& 9.0098e-01 & 8.6977e-01 \\
\hline
\end{tabular}%
}

\par\vspace{0.3em}
\parbox{\linewidth}{\footnotesize
Note: Best values are shown in bold.}

\end{minipage}
\hfill
\begin{minipage}[c]{0.23\textwidth}
\centering
\includegraphics[width=\linewidth]{FIG9}
\captionof{figure}{Min--max normalized radar comparison of four methods across $E_z$, $H_x$, and $H_y$ using $\mathcal{E}_{\mathcal{L}_2}$ error,
RMSE, and $R^2$.}
\label{fig:260923-Radar}

\end{minipage}

\end{table*}
In addition, the convergence curves of the individual loss terms for \eqref{eq:261115-01} are shown in Fig. \ref{fig:260923-MaxCurve}, further supporting the analysis in Section \ref{sec:260923-01}.
\begin{figure}[h]
\begin{center}
\includegraphics[width=8cm]{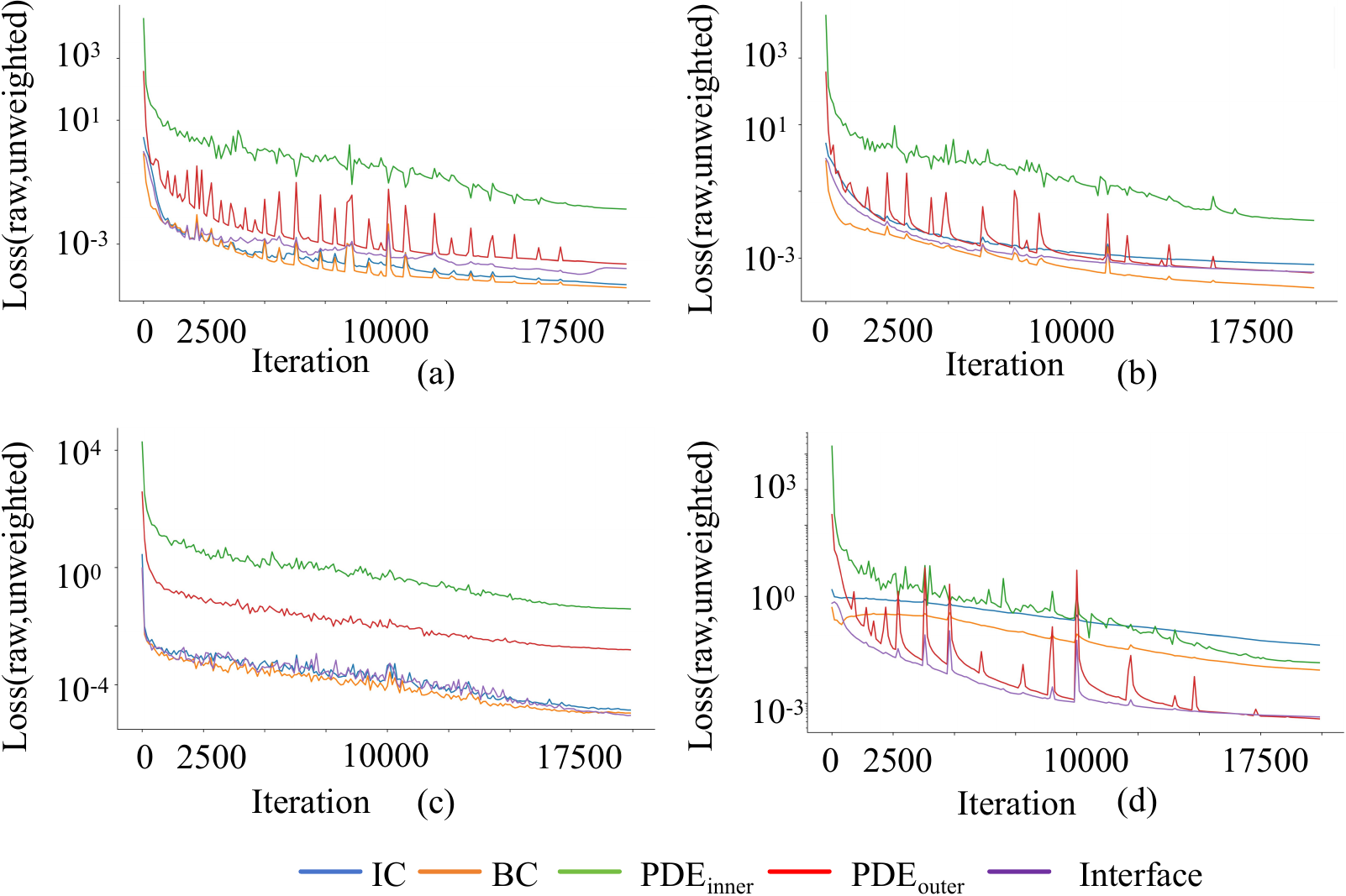}
\caption{Convergence curves of individual loss terms for 2-D TM Maxwell’s equations.
(a) PGME-AWL. 
(b) FIX-PINN. 
(c) ConFIG. 
(d) LIC.}
\label{fig:260923-MaxCurve}
\end{center}
\end{figure}
Note that the LIC method becomes less effective in this case.
Here, both Figs. \ref{fig:260923-heatcurve}(d) and \ref{fig:260923-MaxCurve}(d) exhibit convergence behaviors indicative of gradient conflicts.
These results 
further indicate
 that feedback-based loss balancing cannot tackle the gradient conflict.
Furthermore, the reconstruction errors near the interfaces, as shown in Fig. \ref{fig:260923-01}, further highlight the necessity for investigating physical-field reconstruction in heterogeneous media.
\subsubsection{Ablation study}
To access the contribution of each component
estimation, we compare PGME-AWL with
its variant excluding this component.
Table~\ref{tab:maxwell-ablation} reports the
mean and standard deviation of reconstruction
criteria over seven random seeds.
Although removing the first-order moment slightly reduces the mean reconstruction error, it increases the standard deviation for all three Maxwell field components.
On the other hand, removing the second-order moment increases both the mean errors and their variability.
Removing both moments increases the relative $L_2$ errors of $H_x$ and $H_y$ by $36.1\%$ and $43.7\%$, respectively, while also increasing their standard deviations.
These observations suggest that the first-order moment primarily contributes to reconstruction consistency, while the second-order moment plays a more
prominent role in improving accuracy and stability.
Consequently, the results show that the two moments serve complementary purposes; removing any component will weaken the overall  performance of PGME-AWL.

\begin{table*}[t]
\centering
\caption{Ablation study of moment estimation
for Maxwell field reconstruction
(mean $\pm$ standard deviation over seven random seeds).}
\label{tab:maxwell-ablation}
\renewcommand{\arraystretch}{0.8}
\setlength{\tabcolsep}{4pt}
\begin{tabular}{ccccc}
\hline
Method & Criteria & $E_z$ & $H_x$ & $H_y$ \\
\hline
\multirow{3}{*}{PGME-AWL}
& $\mathcal{E}_{L_2}$
& $3.1781\times 10^{-3}\pm1.5235\times 10^{-3}$
& $6.1858\times 10^{-2}\pm3.5786\times 10^{-2}$
& $7.2533\times 10^{-2}\pm4.8465\times 10^{-2}$ \\
& RMSE
& $2.5897\times 10^{-3}\pm1.2414\times 10^{-3}$
& $5.4530\times 10^{-3}\pm3.1546\times 10^{-3}$
& $5.2274\times 10^{-3}\pm3.4930\times 10^{-3}$ \\
& $R^2$
& $9.9979\times 10^{-1}\pm1.9300\times 10^{-4}$
& $9.9508\times 10^{-1}\pm6.3050\times 10^{-3}$
& $9.9273\times 10^{-1}\pm1.0684\times 10^{-2}$ \\
\hline
\multirow{3}{*}{\tabincell{c}{Remove first \\moment}}
& $\mathcal{E}_{L_2}$
& $2.7740\times 10^{-3}\pm1.6799\times 10^{-3}$
& $6.1426\times 10^{-2}\pm4.0855\times 10^{-2}$
& $7.1020\times 10^{-2}\pm5.1993\times 10^{-2}$ \\
& RMSE
& $2.2604\times 10^{-3}\pm1.3689\times 10^{-3}$
& $5.4151\times 10^{-3}\pm3.6018\times 10^{-3}$
& $5.1183\times 10^{-3}\pm3.7470\times 10^{-3}$ \\
& $R^2$
& $9.9983\times 10^{-1}\pm2.4400\times 10^{-4}$
& $9.9480\times 10^{-1}\pm7.6940\times 10^{-3}$
& $9.9264\times 10^{-1}\pm1.2036\times 10^{-2}$ \\
\hline
\multirow{3}{*}{\tabincell{c}{Remove second \\moment}}
& $\mathcal{E}_{L_2}$
& $3.4236\times 10^{-3}\pm2.7535\times 10^{-3}$
& $6.7277\times 10^{-2}\pm5.4763\times 10^{-2}$
& $8.4225\times 10^{-2}\pm8.7675\times 10^{-2}$ \\
& RMSE
& $2.7898\times 10^{-3}\pm2.2437\times 10^{-3}$
& $5.9309\times 10^{-3}\pm4.8277\times 10^{-3}$
& $6.0698\times 10^{-3}\pm6.3183\times 10^{-3}$ \\
& $R^2$
& $9.9969\times 10^{-1}\pm5.6300\times 10^{-4}$
& $9.9290\times 10^{-1}\pm1.2511\times 10^{-2}$
& $9.8632\times 10^{-1}\pm2.8667\times 10^{-2}$ \\
\hline
\multirow{3}{*}{\makecell[l]{Remove first and \\\and second moments}}
& $\mathcal{E}_{L_2}$
& $3.7706\times 10^{-3}\pm1.8946\times 10^{-3}$
& $8.4216\times 10^{-2}\pm7.2246\times 10^{-2}$
& $1.0426\times 10^{-1}\pm1.1321\times 10^{-1}$ \\
& RMSE
& $3.0725\times 10^{-3}\pm1.5439\times 10^{-3}$
& $7.4241\times 10^{-3}\pm6.3689\times 10^{-3}$
& $7.5138\times 10^{-3}\pm8.1585\times 10^{-3}$ \\
& $R^2$
& $9.9970\times 10^{-1}\pm3.0700\times 10^{-4}$
& $9.8843\times 10^{-1}\pm2.1280\times 10^{-2}$
& $9.7815\times 10^{-1}\pm4.7144\times 10^{-2}$ \\
\hline
\end{tabular}
\end{table*}

\if false
\begin{table*}[h]
\centering
\caption{Field reconstruction performance of the Maxwell ablation study.}
\label{tab:maxwell-ablation}
\setlength{\tabcolsep}{2.8pt}
\begin{tabular}{cc*{6}{S}}
\hline
Method & Criteria
& \multicolumn{2}{c}{$E_z$}
& \multicolumn{2}{c}{$H_x$}
& \multicolumn{2}{c}{$H_y$} \\
\cline{3-4} \cline{5-6} \cline{7-8}
& & {$E_{z_1}$} & {$E_{z_2}$}
& {$H_{x_1}$} & {$H_{x_2}$}
& {$H_{y_1}$} & {$H_{y_2}$} \\
\hline
\multirow{3}{*}{Remove bias correction}     
& $\mathcal{E}_{\mathcal{L}_2}$ & 1.5816e-03 & 2.0455e-03 & 4.8492e-02 & 3.3409e-02 & 9.2515e-02 & 3.3550e-02 \\
& RMSE & 1.7585e-03 & 1.4885e-03 & 4.5649e-03 & 2.8962e-03 & 4.1612e-03 & 2.5855e-03 \\
& $R^2$ & 9.9977e-01 & 9.9986e-01 & 9.9765e-01 & 9.9888e-01 & 9.9144e-01 & 9.9887e-01 \\
\hline
\multirow{3}{*}{Remove Fourier features}
& $\mathcal{E}_{\mathcal{L}_2}$ & 8.7133e-04 & 2.4736e-03 & 2.5862e-02 & 1.8264e-02 & 4.0740e-02 & 1.6583e-02 \\
& RMSE & 9.6877e-04 & 1.8000e-03 & 2.4346e-03 & 1.5833e-03 & 1.8325e-03 & 1.2779e-03 \\
& $R^2$ & 9.9993e-01 & 9.9979e-01 & 9.9933e-01 & 9.9967e-01 & 9.9834e-01 & 9.9973e-01 \\
\hline
\multirow{3}{*}{\tabincell{c}{Rmove upper bound\\and normalization}}
& $\mathcal{E}_{\mathcal{L}_2}$ & 2.8080e-03 & 3.1147e-03 & 9.0949e-02 & 6.1830e-02 & 1.7121e-01 & 5.6260e-02 \\
& RMSE & 3.1220e-03 & 2.2666e-03 & 8.5616e-03 & 5.3601e-03 & 7.7009e-03 & 4.3356e-03 \\
& $R^2$ & 9.9927e-01 & 9.9967e-01 & 9.9173e-01 & 9.9618e-01 & 9.7069e-01 & 9.9684e-01 \\
\hline
\multirow{3}{*}{Remove second moment}
& $\mathcal{E}_{\mathcal{L}_2}$ & 1.5576e-03 & 2.1682e-03 & 4.7084e-02 & 3.2224e-02 & 8.4506e-02 & 3.0154e-02 \\
& RMSE & 1.7318e-03 & 1.5778e-03 & 4.4323e-03 & 2.7935e-03 & 3.8010e-03 & 2.3237e-03 \\
& $R^2$ & 9.9977e-01 & 9.9984e-01 & 9.9778e-01 & 9.9896e-01 & 9.9286e-01 & 9.9909e-01 \\
\hline
\multirow{3}{*}{Remove normalization}
& $\mathcal{E}_{\mathcal{L}_2}$ & 7.9986e-04 & 1.0257e-03 & 4.1964e-02 & 1.7748e-02 & 7.9683e-02 & 1.9332e-02 \\
& RMSE & 8.8930e-04 & 7.4640e-04 & 3.9504e-03 & 1.5385e-03 & 3.5841e-03 & 1.4898e-03 \\
& $R^2$ & 9.9994e-01 & 9.9996e-01 & 9.9824e-01 & 9.9969e-01 & 9.9365e-01 & 9.9963e-01 \\
\hline
\multirow{3}{*}{Remove upper bound}
& $\mathcal{E}_{\mathcal{L}_2}$ & 1.3682e-03 & 1.8417e-03 & 4.0753e-02 & 2.6450e-02 & 7.4019e-02 & 2.7681e-02 \\
& RMSE & 1.5212e-03 & 1.3402e-03 & 3.8363e-03 & 2.2930e-03 & 3.3293e-03 & 2.1332e-03 \\
& $R^2$ & 9.9983e-01 & 9.9988e-01 & 9.9834e-01 & 9.9930e-01 & 9.9452e-01 & 9.9923e-01 \\
\hline
\end{tabular}
\end{table*}
\fi
\section{Conclusion}\label{sec:260825-04}

In this study, a data-physics-hybrid method, PGME-AWL,
is proposed for physical field reconstruction
in heterogeneous media.
The method dynamically coordinates heterogeneous loss
objectives by estimating the first- and second-order
moments of their relative optimization deviations,
thereby regulating the direction and scale
of weight adaptation.
By exploiting the relative optimization dynamics of
individual objectives, MEAW provides a general
loss-coordination mechanism that does not rely on
a specific governing PDE.
Combined with a decouple--couple training strategy,
PGME-AWL balances global optimization with the local
convergence of individual objectives,
which is further supported by theoretical analysis.
Extensive experiments on representative heterogeneous
PDE systems demonstrate the competitive reconstruction
accuracy of PGME-AWL compared with SOTA methods,
particularly when the loss terms exhibit substantial
differences in optimization dynamics.
On the heterogeneous Maxwell benchmark,
PGME-AWL achieves up to a 96.40\% reduction in
relative $L_2$ error and RMSE and a 17.91\%
improvement in $R^2$ compared with the
corresponding baselines.
Ablation, noise-robustness, and sensitivity analyses
further demonstrate the effectiveness and robustness
of the proposed method.

Future work will extend PGME-AWL to complex
heterogeneous systems involving irregular or
evolving interfaces, coupled multiphysics processes,
and large-scale spatiotemporal domains,
while exploring its practical applicability
to industrial field reconstruction
from sparse and noisy measurements.
The extension of MEAW to other multi-objective
learning settings will also be investigated.
\appendices
\section{Additional Analysis of PGME-AWL Performance}
To provide further insights into the performance of PGME-AWL, 
we conduct additional experiments on the following heterogeneous 
N--S equations:
\begin{align}\notag 
&\rho_k\left(\frac{\partial u}{\partial t}
+u\frac{\partial u}{\partial x}
+v\frac{\partial u}{\partial y}\right)
=-\frac{\partial p}{\partial x}
+\mu_k\left(\frac{\partial^2 u}{\partial x^2}
+\frac{\partial^2 u}{\partial y^2}\right)+f_k^x,\\ \notag 
&\rho_k\left(\frac{\partial v}{\partial t}
+u\frac{\partial v}{\partial x}
+v\frac{\partial v}{\partial y}\right)
=-\frac{\partial p}{\partial y}
+\mu_k\left(\frac{\partial^2 v}{\partial x^2}
+\frac{\partial^2 v}{\partial y^2}\right)+f_k^y,\\ \notag 
&\frac{\partial u}{\partial x}+\frac{\partial v}{\partial y}=0,
\end{align}
Here, $(x,y)\in[0,1]^2$, $t\in[0,1]$, and
$k\in\{1,2\}$ indexes the subdomains.
The variables $u$, $v$, and $p$ denote the velocity
components and pressure, while $\rho_k$, $\mu_k$,
and $(f_k^x,f_k^y)$ represent the density,
dynamic viscosity, and source terms, respectively.
The irregular interface is defined by
$\Gamma=\{(x,y):r=R(\theta)\}$, where
$\displaystyle
R(\theta)=r_0[1+\varepsilon\cos(m\theta)],
$
$r=\sqrt{(x-x_c)^2+(y-y_c)^2}$ and
$\theta=\operatorname{atan2}(y-y_c,x-x_c)$.
We set $(x_c,y_c)=(0.5,0.5)$, $r_0=0.4$,
$\varepsilon=0.15$, and $m=4$.
The interface partitions the domain into
$\Omega_1=\{r<R(\theta)\}$ and
$\Omega_2=\{r>R(\theta)\}$, with piecewise-constant
properties $(\rho_1,\mu_1)=(2,2)$ and
$(\rho_2,\mu_2)=(1,1)$.
At $\Gamma$, velocity and normal traction
continuity are imposed:
$\displaystyle
[u]_\Gamma=[v]_\Gamma=0,\ 
[\boldsymbol{\sigma}\boldsymbol{n}]_\Gamma
=\boldsymbol{0},
$
where
$\boldsymbol{\sigma}=-p\boldsymbol{I}
+\mu(\nabla\boldsymbol{u}
+\nabla\boldsymbol{u}^{\top})$
is the Cauchy stress tensor,
$\boldsymbol{u}=(u,v)^\top$, and
$\boldsymbol{n}$ is the unit interface normal.
Since pressure may be discontinuous across
the viscosity interface, no separate
pressure-continuity condition is imposed.

\if false
The analytical solution is constructed from the base stream function
$\psi_b=A\cos(t)\left[\sin(\pi x)\sin(\pi y)
+\beta\sin(2\pi x)\sin(2\pi y)\right]$, with $A=0.25$ and
$\beta=0.15$. The base fields are
$u_b=\partial\psi_b/\partial y$,
$v_b=-\partial\psi_b/\partial x$, and
$p_b=P_0\cos(t)\left[\sin(\pi x)\cos(\pi y)
+\beta\sin(2\pi x)\cos(2\pi y)\right]$, with $P_0=8.0$.
The inner solution is
$(u_1,v_1,p_1)=(u_b,v_b,p_b)$. In the outer region, a smooth kink is
added near the interface:
$\psi_2=\psi_b+c(\theta,t)g^2e^{-g/W}$,
$g=r-R(\theta)$, with $W=0.8$, and
$u_2=\partial\psi_2/\partial y$,
$v_2=-\partial\psi_2/\partial x$. The corresponding pressure is
$p_2=p_b+p_{\mathrm{jump}}(\theta,t)$, where $c(\theta,t)$ and
$p_{\mathrm{jump}}(\theta,t)$ are determined so that the velocity- and
traction-continuity conditions at $\Gamma$ are satisfied exactly.

The source terms are obtained by substituting the analytical solution
into the governing equations:
$f_k^x=\rho_k\left(\frac{\partial u}{\partial t}
+u\frac{\partial u}{\partial x}
+v\frac{\partial u}{\partial y}\right)
+\frac{\partial p}{\partial x}
-\mu_k\left(\frac{\partial^2 u}{\partial x^2}
+\frac{\partial^2 u}{\partial y^2}\right)$,
and similarly for $f_k^y$.
\fi 

In this case, the network architecture and optimization settings follow
Section~\ref{sec:260923-01}, except for the RFF embedding $\boldsymbol B\in\mathbb R^{30\times3}$ ($\sigma=2.0$), $\eta_w=0.01$ and weight bounds $(w_{\min},w_{\max})=(0.2,100)$.
Training uses $(N_{\mathrm{IC},1},N_{\mathrm{IC},2})
=(2000,3000)$ IC points,
$N_{\mathrm{BC}}=4000$ BC points,
$N_{\mathrm{ref}}=200$ pressure-reference points
at $(0.05,0.05)$,
$(N_{\mathrm{PDE},1},N_{\mathrm{PDE},2})
=(6000,8000)$ PDE collocation points,
and $N_{\Gamma}=2000$ interface points.
Figs.~\ref{fig:ns_heatmap}(a)-(c) present the reconstructed
fields at $t=0.3$, with pressure centered
by subtracting its global mean. Furthermore, Figs.~\ref{fig:ns_heatmap}(d)-(i) compare the predicted and exact profiles of $u$, $v$, and   $p$ along the $x$-direction at $y=0.3$ and $y=0.7$.
\begin{figure}[h]
\begin{center}
\includegraphics[width=8cm]{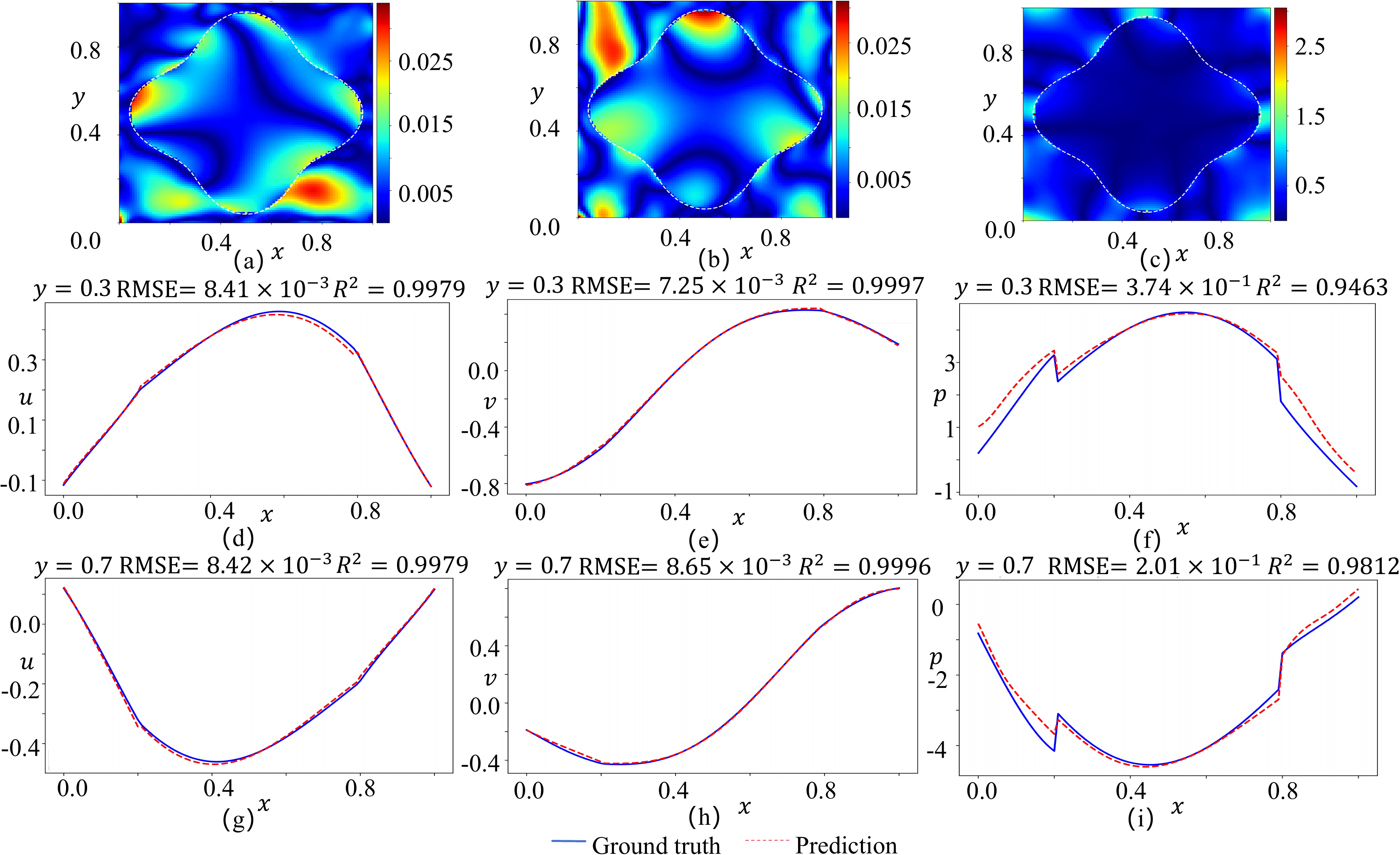}
\caption{
Reconstruction results for the heterogeneous
N-S equations at $t=0.3$.
(a)--(c) Spatial distributions of absolute prediction
errors for $u$, $v$, and $p$, respectively.
(d)--(i) Comparisons of predicted and exact field profiles
along the $x$-direction at $y=0.3$ and $y=0.7$,
respectively, with columns corresponding to $u$, $v$,
and $p$ from left to right.}
\label{fig:ns_heatmap}
\end{center}
\end{figure}

\begin{table*}[h]
\centering
\caption{Field reconstruction performance for the heterogeneous-media N-S equations benchmark}
\label{tab:ns_result}
\setlength{\tabcolsep}{2.8pt}

\begin{tabular}{cc*{6}{S}}
\hline
Method & Criteria
& \multicolumn{2}{c}{$u$}
& \multicolumn{2}{c}{$v$}
& \multicolumn{2}{c}{$\tilde{p}$} \\
\cline{3-4} \cline{5-6} \cline{7-8}
& & {$\Omega_1$} & {$\Omega_2$}
  & {$\Omega_1$} & {$\Omega_2$}
  & {$\Omega_1$} & {$\Omega_2$} \\
\hline

\multirow{3}{*}{\tabincell{c}{PGME-\\AWL}}
&  $\mathcal{E}_{\mathcal{L}_2}$
& {\bfseries 2.4375e-02}
& {\bfseries 2.7771e-02}
& {\bfseries 2.2928e-02}
& {\bfseries 2.6536e-02}
& {\bfseries 4.5276e-02}
& {\bfseries 1.2527e-01} \\

& RMSE
& {\bfseries 9.5841e-03}
& {\bfseries 1.0023e-02}
& {\bfseries 9.0151e-03}
& {\bfseries 9.5774e-03}
& {\bfseries 1.7557e-01}
& {\bfseries 4.9674e-01} \\

& $R^2$
& {\bfseries 9.9941e-01}
& {\bfseries 9.9923e-01}
& {\bfseries 9.9947e-01}
& {\bfseries 9.9930e-01}
& {\bfseries 9.9795e-01}
& {\bfseries 9.8431e-01} \\
\hline

\multirow{3}{*}{FIX-PINN}
&  $\mathcal{E}_{\mathcal{L}_2}$
& 1.2812e-01 & 1.7075e-01
& 1.8687e-01 & 1.9250e-01
& 1.2507e-01 & 2.9242e-01 \\

& RMSE
& 5.0377e-02 & 6.1628e-02
& 7.3475e-02 & 6.9479e-02
& 4.8501e-01 & 1.1595e+00 \\

& $R^2$
& 9.8359e-01 & 9.7085e-01
& 9.6508e-01 & 9.6294e-01
& 9.8436e-01 & 9.1449e-01 \\
\hline

\multirow{3}{*}{ConFIG}
&  $\mathcal{E}_{\mathcal{L}_2}$
& 1.1232e-01 & 1.1265e-01
& 1.5434e-01 & 1.1427e-01
& 3.9801e-01 & 5.5555e-01 \\

& RMSE
& 4.4162e-02 & 4.0658e-02
& 6.0686e-02 & 4.1245e-02
& 1.5434 & 2.2029 \\

& $R^2$
& 9.8739e-01 & 9.8731e-01
& 9.7618e-01 & 9.8694e-01
& 8.4159e-01 & 6.9136e-01 \\
\hline

\multirow{3}{*}{\tabincell{c}{LIC}}
&  $\mathcal{E}_{\mathcal{L}_2}$
& 5.6763e-01 & 7.5886e-01
& 6.3066e-01 & 8.5626e-01
& 2.1308e-01 & 3.1874e-01 \\

& RMSE
& 2.2319e-01 & 2.7389e-01
& 2.4797e-01 & 3.0905e-01
& 8.2630e-01 & 1.2639e+00 \\

& $R^2$
& 6.7779e-01 & 4.2413e-01
& 6.0227e-01 & 2.6682e-01
& 9.5460e-01 & 8.9841e-01 \\
\hline

\end{tabular}

\par\vspace{0.3em}
\parbox{\linewidth}{\footnotesize
Note:  Best values are shown in bold.}

\end{table*}
\subsubsection{Robustness}
To assess the robustness of PGME-AWL to measurement noise,
we introduce additive noise at varying signal-to-noise
ratios (SNRs). As shown in Table~\ref{tab:snr_global},
PGME-AWL maintains consistent reconstruction accuracy
across a wide range of noise levels, demonstrating
its robustness to noisy observations.

\begin{table*}[h]
\renewcommand{\arraystretch}{0.9}
\caption{Evaluation Criteria For Noisy Signal With Various SNRs By PGME-AWL}
\label{tab:snr_global}
\centering
\footnotesize
\setlength{\tabcolsep}{3pt}
\begin{tabular}{@{}ccccccccccc@{}}
\hline
\multirow{2}{*}{Item} & \multirow{2}{*}{SNR} & \multicolumn{3}{c}{$u$} & \multicolumn{3}{c}{$v$} & \multicolumn{3}{c}{$p$} \\
\cline{3-5} \cline{6-8} \cline{9-11}
 & &  $\mathcal{E}_{\mathcal{L}_2}$ & RMSE & $R^2$ &  $\mathcal{E}_{\mathcal{L}_2}$ & RMSE & $R^2$ &  $\mathcal{E}_{\mathcal{L}_2}$ & RMSE & $R^2$ \\
\hline
1 & 20 & $2.1121\times10^{-2}$ & $7.9692\times10^{-3}$ & $9.9955\times10^{-1}$
   & $2.7423\times10^{-2}$ & $1.0347\times10^{-2}$ & $9.9925\times10^{-1}$
   & $8.0665\times10^{-2}$ & $3.1637\times10^{-1}$ & $9.9349\times10^{-1}$ \\
2 & 15 & $3.4411\times10^{-2}$ & $1.2984\times10^{-2}$ & $9.9882\times10^{-1}$
   & $3.5754\times10^{-2}$ & $1.3490\times10^{-2}$ & $9.9872\times10^{-1}$
   & $9.9269\times10^{-2}$ & $3.8934\times10^{-1}$ & $9.9015\times10^{-1}$ \\
3 & 10 & $4.2499\times10^{-2}$ & $1.6035\times10^{-2}$ & $9.9819\times10^{-1}$
   & $4.6538\times10^{-2}$ & $1.7560\times10^{-2}$ & $9.9783\times10^{-1}$
   & $9.4261\times10^{-2}$ & $3.6970\times10^{-1}$ & $9.9112\times10^{-1}$ \\
4 & 5  & $8.3271\times10^{-2}$ & $3.1419\times10^{-2}$ & $9.9307\times10^{-1}$
   & $8.7552\times10^{-2}$ & $3.3035\times10^{-2}$ & $9.9234\times10^{-1}$
   & $1.8375\times10^{-1}$ & $7.2067\times10^{-1}$ & $9.6624\times10^{-1}$ \\
5 & 1  & $8.8283\times10^{-2}$ & $3.3310\times10^{-2}$ & $9.9221\times10^{-1}$
   & $1.2439\times10^{-1}$ & $4.6934\times10^{-2}$ & $9.8453\times10^{-1}$
   & $3.0399\times10^{-1}$ & $1.1923$  & $9.0759\times10^{-1}$ \\
6 &Baseline & $2.5993\times10^{-2}$ & $9.8074\times10^{-3}$ & $9.9932\times10^{-1}$
   & $2.4654\times10^{-2}$ & $9.3021\times10^{-3}$ & $9.9939\times10^{-1}$
   & $9.6008\times10^{-2}$ & $3.7655\times10^{-1}$ & $9.9078\times10^{-1}$ \\
\hline
\end{tabular}
\par\vspace{2pt}
\end{table*}

\subsubsection{Sensitivity analysis}
The sensitivity of PGME-AWL to the network hyperparameters is further
investigated using the heterogeneous N--S equations, with the quantitative
results summarized in Table \ref{tab:sensitivity}. The baseline configuration
is set to $h=128$, $d=4$, $n_f=30$, and $\sigma=2.0$.

Overall, PGME-AWL achieves reliable reconstruction performance over a
reasonable range of network configurations. Increasing the network capacity
generally improves the reconstruction accuracy, whereas insufficient width or
depth leads to performance degradation. The RFF frequency scale also affects
the reconstruction performance, particularly when an excessively large
$\sigma$ is adopted. These results indicate that an appropriate network
capacity and frequency scale are sufficient for PGME-AWL to achieve accurate
field reconstruction. Exhaustive enumeration of hyperparameter combinations
is therefore unnecessary and would introduce additional computational cost.
Accordingly, the baseline configuration is adopted throughout this work as a
practical trade-off between reconstruction accuracy and computational
complexity.

\begin{table*}[h]
\renewcommand{\arraystretch}{0.9}
\caption{Sensitivity Analysis Of Network Hyperparameters}
\label{tab:sensitivity}
\centering
\footnotesize
\setlength{\tabcolsep}{2pt}
\begin{tabular}{@{}ccccccccccc@{}}
\hline
\multirow{2}{*}{Item} & \multirow{2}{*}{Configuration} & \multicolumn{3}{c}{$u$} & \multicolumn{3}{c}{$v$} & \multicolumn{3}{c}{$p$} \\
\cline{3-5} \cline{6-8} \cline{9-11}
 & &  $\mathcal{E}_{\mathcal{L}_2}$ & RMSE & $R^2$ &  $\mathcal{E}_{\mathcal{L}_2}$ & RMSE & $R^2$ &  $\mathcal{E}_{\mathcal{L}_2}$ & RMSE & $R^2$ \\
\hline
1 & Baseline & $2.5993\times10^{-2}$ & $9.8074\times10^{-3}$ & $9.9932\times10^{-1}$
 & $2.4654\times10^{-2}$ & $9.3021\times10^{-3}$ & $9.9939\times10^{-1}$
 & $9.6008\times10^{-2}$ & $3.7655\times10^{-1}$ & $9.9078\times10^{-1}$ \\
2 & $h=64$ & $1.8841\times10^{-1}$ & $7.1090\times10^{-2}$ & $9.6450\times10^{-1}$
 & $1.5112\times10^{-1}$ & $5.7020\times10^{-2}$ & $9.7716\times10^{-1}$
 & $2.0158\times10^{-1}$ & $7.9061\times10^{-1}$ & $9.5937\times10^{-1}$ \\
3 & $h=256$ & $5.9224\times10^{-3}$ & $2.2346\times10^{-3}$ & $9.9997\times10^{-1}$
 & $6.7241\times10^{-3}$ & $2.5371\times10^{-3}$ & $9.9996\times10^{-1}$
 & $3.8548\times10^{-2}$ & $1.5119\times10^{-1}$ & $9.9851\times10^{-1}$ \\
4 & $d=2$ & $6.0707\times10^{-2}$ & $2.2906\times10^{-2}$ & $9.9632\times10^{-1}$
 & $5.6348\times10^{-2}$ & $2.1261\times10^{-2}$ & $9.9683\times10^{-1}$
 & $1.6318\times10^{-1}$ & $6.4000\times10^{-1}$ & $9.7337\times10^{-1}$ \\
5 & $d=6$ & $8.2012\times10^{-3}$ & $3.0944\times10^{-3}$ & $9.9993\times10^{-1}$
 & $8.6349\times10^{-3}$ & $3.2581\times10^{-3}$ & $9.9993\times10^{-1}$
 & $4.3190\times10^{-2}$ & $1.6940\times10^{-1}$ & $9.9814\times10^{-1}$ \\
6 & $\sigma=1.0$ & $8.1578\times10^{-3}$ & $3.0780\times10^{-3}$ & $9.9993\times10^{-1}$
 & $8.0334\times10^{-3}$ & $3.0311\times10^{-3}$ & $9.9994\times10^{-1}$
 & $3.6966\times10^{-2}$ & $1.4498\times10^{-1}$ & $9.9863\times10^{-1}$ \\
7 & $\sigma=3.0$ & $5.7643\times10^{-1}$ & $2.1749\times10^{-1}$ & $6.6773\times10^{-1}$
 & $6.0988\times10^{-1}$ & $2.3011\times10^{-1}$ & $6.2805\times10^{-1}$
 & $8.0538\times10^{-1}$ & $3.1588$             & $3.5137\times10^{-1}$ \\
\hline
\end{tabular}
\par\vspace{2pt}
{\footnotesize Note:  Here, $h$ denotes the hidden width, $d$ denotes the hidden depth, $n_f$ denotes the number of random Fourier features, and $\sigma$ denotes the frequency scale of the random Fourier features. The pressure metrics are evaluated after subtracting the global mean.}
\end{table*}

\subsubsection{Computational Complexity Analysis}
\label{sec:complexity}

To evaluate the computational overhead of loss
balancing, we compare PGME-AWL with the baseline
methods listed in Table~\ref{tab:260822}
under identical experimental settings.
The analysis focuses exclusively on the
additional computational and memory costs
introduced by loss-balancing mechanisms,
excluding the shared PINN computations.
Let $P$ denote the number of trainable parameters.
\begin{table}[h]
\centering
\caption{Additional computational complexity
of loss-balancing mechanisms.}
\label{tab:complexity}
\renewcommand{\arraystretch}{1.15}
\setlength{\tabcolsep}{3pt}
\begin{tabular}{ccc}
\hline
Method & Additional time & Extra memory \\
\hline
ConFIG
& $\mathcal{O}(\Delta C_{\mathrm{grad}}+PS^2)$
& $\mathcal{O}(PS)$ \\
LIC
& $\mathcal{O}(S)$
& $\mathcal{O}(S)$ \\
PGME-AWL
& $\mathcal{O}(S)$
& $\mathcal{O}(S)$ \\
\hline
\end{tabular}
\end{table}Here, $\Delta C_{\mathrm{grad}}$ denotes the
additional cost of computing loss-specific
parameter gradients relative to a single
backward pass of the composite loss.
As shown in Table~\ref{tab:complexity},
PGME-AWL requires only $\mathcal{O}(S)$
additional time and memory for adaptive
weight adjustment, without explicit
loss-specific gradient coordination.


%

\if false
\section{}
Appendix two text goes here.

\section*{Acknowledgment}

The authors would like to thank...
\fi

\ifCLASSOPTIONcaptionsoff
  \newpage
\fi



%
\bibliographystyle{IEEEtran}
\bibliography{references}

\if false
\begin{IEEEbiography}{Michael Shell}
Biography text here.
\end{IEEEbiography}

\begin{IEEEbiographynophoto}{John Doe}
Biography text here.
\end{IEEEbiographynophoto}


\begin{IEEEbiographynophoto}{Jane Doe}
Biography text here.
\end{IEEEbiographynophoto}
\fi

\end{document}